%% file: main.tex
\documentclass[sigconf]{acmart}

\usepackage{booktabs}
\usepackage{graphicx}
\usepackage{amsmath}
\usepackage{multirow}
\usepackage{tikz}
\usetikzlibrary{arrows.meta,positioning}
\tikzset{alt/.code={}}

\copyrightyear{2027}
\acmYear{2027}
\setcopyright{cc}
\setcctype{by}
\acmConference[HRI '27]{Proceedings of the 2027 ACM/IEEE International Conference on Human-Robot Interaction}{March 08--12, 2027}{Santa Clara, CA, USA}
\acmBooktitle{Proceedings of the 2027 ACM/IEEE International Conference on Human-Robot Interaction (HRI '27), March 08--12, 2027, Santa Clara, CA, USA}
\acmDOI{10.1145/3833868.3874458}
\acmISBN{979-8-4007-2893-8/2027/03}
\newcommand{\supref}[1]{\ref{#1}}

\makeatletter
\g@addto@macro\@copyrightowner{\\This is the authors' version of the work. The definitive Version of Record will be published in the Proceedings of the 2027 ACM/IEEE International Conference on Human-Robot Interaction (HRI '27).}
\let\acmbibcitation\@mkbibcitation
\def\@mkbibcitation{\begingroup\def\ref##1{11}\acmbibcitation\endgroup}
\makeatother

\begin{document}
\emergencystretch=1.5em
\brokenpenalty=100
\raggedbottom

\title[Social Robots and Loneliness]{Social Robots and Loneliness: A Meta-Analysis}

\author{Guy Laban}
\orcid{0000-0002-3796-1804}
\correspondingauthor
\affiliation[obeypunctuation=true]{%
 \department{Department of Industrial Engineering and Management}\\
 \department{The School of Brain Sciences and Cognition}\\
 \department{Azrieli National Center for Autism and Neurodevelopment Research}\\
 \institution{Ben-Gurion University of the Negev}\\
 \city{Beer-Sheva}, \country{Israel}
}
\email{laban@bgu.ac.il}

\author{Dean Ariel}
\orcid{0009-0003-8552-104X}
\affiliation[obeypunctuation=true]{%
 \department{Department of Family Medicine}\\
 \institution{Clalit Health Services}\\
 \city{Tel Aviv}, \country{Israel}
}
\affiliation[obeypunctuation=true]{%
 \department{Stein Faculty of Computer and Information Science}\\
 \institution{Ben-Gurion University of the Negev}\\
 \city{Beer-Sheva}, \country{Israel}
}
\email{deana@post.bgu.ac.il}

\begin{abstract}
Social robots are increasingly deployed to alleviate loneliness, yet loneliness itself may shape how people engage with them. We conducted a systematic review and meta-analysis of 53 studies to examine whether social robots reduce loneliness, how loneliness changes across sustained interaction, and how it shapes people's responses to robots. Controlled trials showed that participants interacting with social robots experienced lower loneliness than those in comparison conditions, although the magnitude of this effect varied considerably and the certainty of evidence was low. Across repeated interaction sessions, we found that loneliness also declined over time. Greater loneliness was associated with increased engagement with robots, without a corresponding increase in attribution of mind. Together, these findings highlight the dual role of loneliness as both an outcome of human--robot interaction and a factor shaping how people approach and engage with robots. Building on these findings, we propose a relational-construal hypothesis, according to which interaction with a robot can alleviate loneliness through a relational pathway only when people come to regard that interaction as part of their social world. We derive testable predictions that distinguish the effects of exposure from the social meaning people assign to human--robot interaction, offering a theoretical framework for understanding when and why social robots may alleviate loneliness.
\end{abstract}



\maketitle

\section{Introduction}
\label{sec:intro}

Loneliness predicts mortality at a magnitude comparable with well-established clinical risk factors~\cite{holtlunstad2015loneliness}, and it is increasingly treated as a public-health concern rather than a private misfortune~\cite{holtlunstad2017potential}. It is not a condition of old age alone. Prevalence varies widely across regions and age bands~\cite{surkalim2022prevalence}, and in a survey of 46,054 people across 237 countries and territories, younger people reported loneliness more often than older people~\cite{barreto2021loneliness}. Social robots are widely proposed as the answer. It is well documented that people respond socially to machines~\cite{broadbent2017interactions}, and there have been explicit calls to use this against loneliness, first through robot therapy for older adults~\cite{shibata2010robot} and more recently through an integrative framework for using companion robots~\cite{odekerken2020mitigating}. Researchers in human--robot interaction (HRI)~\cite{prescott2021friends} and in ethics~\cite{sparrow2006hands,sharkey2012granny} have debated for just as long whether a relationship with a robot is good for the person, and at what cost. Neither side has had evidence that these systems reduce loneliness. Meanwhile robots are already being handed to people as policy rather than as research. A state agency in the United States has distributed more than 800 companion robots to older adults and announced a 95\% reduction in loneliness. It attributes this figure to pilot data, and it reports neither a comparison group nor an inferential test~\cite{nysofa2023elliq}. Before public programmes scale on the promise that robots are a cure for loneliness, we need to answer whether they reduce it at all, by how much, and for whom.

The evidence has been reviewed before, and the reviews do not settle it. They are confined almost entirely to older adults in residential care~\cite{abbott2019robopets,gasteiger2021friends}. They treat loneliness only as an \textit{outcome}, never as a \textit{determinant} of how a person approaches a robot in the first place. They also combine controlled trials with uncontrolled deployments into a single estimate~\cite{mehrabi2025wired,pu2019effectiveness}. That estimate merges a between-group efficacy contrast with uncontrolled within-group change, and the reviews then read it as efficacy.

We address these gaps in three steps. First, we separate controlled trials from uncontrolled deployments throughout, so that evidence for a difference against a comparator is not conflated with change observed during use. Second, we ask what sustained interaction actually tells us about benefit. We examine change across repeated sessions, whether longer or more intensive exposure predicts larger effects, and whether changing the interaction while holding exposure fixed changes loneliness. Third, we reverse the usual direction of analysis and ask whether loneliness changes human–robot interaction, synthesising its association with engagement and with attribution of mind. We also characterise the robot forms and settings on which the controlled evidence is built, so that the pooled estimate is interpreted at the scope the literature can support. Three research questions (RQs) organise the work.

\begin{itemize}\setlength{\itemsep}{1pt}
\item \textbf{RQ1.} To what extent does interacting with a robot reduce loneliness, judged against a comparator condition?
\item \textbf{RQ2.} To what extent does loneliness change across sustained exposure to a robot? We examine this separately in uncontrolled deployments and in controlled trials.
\item \textbf{RQ3.} To what extent does being lonely change the way a person responds to a robot in the first place?
\end{itemize}

The pattern across these analyses motivates a \textit{relational-construal hypothesis} grounded in what loneliness is, namely a perceived discrepancy between the social relationships a person wants and those they experience as having. Exposure to a robot can narrow that discrepancy through a relational pathway only when the interaction is construed as part of the person’s social world rather than merely as use of a device. Loneliness may also shape that process from the outset, because the evidence suggests that lonelier people approach robots more readily without correspondingly attributing more mind to them. We treat this as a hypothesis
and derive the experiments needed to test it.

\section{Background}
\label{sec:background}

\subsection{Types of loneliness}
\label{sec:construct}

Loneliness is the distress arising from a discrepancy between desired and achieved social relations, and is distinct from objective isolation~\cite{hawkley2010loneliness}. Weiss's distinction~\cite{weiss1973loneliness} between \emph{emotional} loneliness (the absence of a singular attachment figure) and \emph{social} loneliness (the absence of an adequate network), which the De~Jong Gierveld scale separates by design~\cite{dejonggierveld2006item}, matters here because the two imply different things about what a robot could plausibly do. A robot may be able to occupy an attachment-like role for one person. A robot is not itself a network, so any effect there has to run through the human contact it enables rather than through the robot as a substitute partner (Section~\ref{sec:accounts}). A second distinction is equally consequential and more often ignored. \emph{State} loneliness is a transient feeling, readily induced in the laboratory by manipulations such as Cyberball~\cite{williams2006cyberball}. \emph{Trait} loneliness is a stable disposition associated with heightened vigilance to social threat and warier appraisal of social partners~\cite{cacioppo2009perceived}. Studies here manipulate the former and measure the latter, often treating the results as interchangeable.

\subsection{Three accounts of how a robot could help}
\label{sec:accounts}

The review is organised around accounts that make different empirical predictions. On a \textbf{tool account}, a companion robot is an activity that occupies time, provides stimulation, and structures the day. Benefit should then scale with exposure, as activity-based interventions for loneliness and isolation generally are designed to do~\cite{masi2010meta,gardiner2016interventions}. On a \textbf{relational account}, benefit depends on whether the interaction is processed as a relationship at all. People respond socially to machines that invite it~\cite{nass2000machines}, and they attribute mind more or less readily depending on their social motivation~\cite{epley2007seeing}. Benefit should appear early, settle once a bond forms or fails to, depend on how the interaction is framed, and then change little with dose. On a \textbf{mediating account}, the robot's contribution is neither the time it fills nor the bond it forms, but the human contact it routes. A robot in a shared space can occasion conversation with staff, family or other residents. Among the included studies, a telepresence platform transmits a specific other person~\cite{hung2025telepresence} and a screen-mediated system carries a scheduled human call~\cite{follmann2021reducing}, so this account is not hypothetical here. It also predicts something the other two do not. The effect should show on the \emph{social} dimension as well as the emotional one, and should track the human contact the robot enables rather than the robot's own qualities.

The three accounts part company on four testable points, namely whether benefit grows with exposure, whether content matters at fixed exposure, whether it matters that the robot is granted mind, and whether the effect appears on the social dimension. Only the second is decisive on its own. An absence of dose--response across studies is weak evidence against the tool account, since the loneliness interventions that do work are not obviously dose-ordered either~\cite{gardiner2016interventions}. The largest gains in that literature come from changing how people construe social situations rather than from giving them more of an activity~\cite{masi2010meta}, and no study here randomly assigned more exposure against less. So we treat the exposure analysis as establishing something narrower. Exposure lacks criterion validity as a surrogate outcome, whichever mechanism is right.

\subsection{Gaps in prior reviews}

Existing syntheses of robots and loneliness share three features \cite{mehrabi2025wired,pu2019effectiveness,abbott2019robopets,gasteiger2021friends}. They are almost all confined to older adults, and usually to residential care, so little is synthesised about the younger ages at which loneliness is also prevalent~\cite{surkalim2022prevalence}; the exception is an umbrella review spanning the lifespan, which covers health and wellbeing broadly rather than loneliness specifically~\cite{nichol2024exploring}. They treat loneliness solely as an outcome, so there is almost no synthesis of the reverse direction, that is, of whether being lonely changes how a person approaches a robot in the first place. They also pool controlled and uncontrolled designs. The most recent of them synthesises 19 studies in a single model with design entered as a moderator, and reports that studies with a control group return the larger effect~\cite{mehrabi2025wired}. We read that difference not as a moderator to be adjusted for but as evidence that the two designs estimate different quantities, and analyse them apart throughout.

\subsection{Evidence needed for a loneliness intervention}
\label{sec:assumptions}

For a loneliness intervention, sustained interaction is not itself evidence of benefit. Engagement is widely used in HRI despite substantial variation in how it is defined and measured~\cite{sorrentino2024engagement}, and long-term social-robot studies routinely report repeated use and interaction duration~\cite{matheus2025longterm}. These establish that interaction occurred, but they do not establish that loneliness changed. A change during a deployment also does not establish that the robot caused it.
There is also no reason to assume that more interaction is necessarily the active ingredient. Loneliness interventions work through different routes~\cite{lasgaard2026loneliness,coppola2025mechanistic}, and robot interaction may likewise matter through its amount, its content, or the social meaning assigned to it~\cite{laban2026sharing}. The intervention itself also varies substantially. A robotic pet, a conversational humanoid and a telepresence platform need not address the same social need or operate through the same mechanism~\cite{henschel2021social}, even though all are discussed as ``social robots''~\cite{odekerken2020mitigating,ahmed2024companionship}.
Finally, loneliness may shape the interaction through which any benefit is supposed to occur. In longitudinal HRI, participants reporting greater loneliness and stress also disclosed more about friendship and social connection~\cite{laban2025people}. Loneliness-focused HRI therefore faces a two-sided problem. Robot interaction may change loneliness, while loneliness may also change how the robot is approached and experienced.
\section{Method}
\label{sec:method}

The review follows the Preferred Reporting Items for Systematic reviews and Meta-Analyses (PRISMA)~2020 statement~\cite{page2021prisma}. The review was registered on the Open Science Framework (OSF; \url{https://doi.org/10.17605/OSF.IO/MUK5T}). The review was conducted with no dedicated funding and no competing interests. The registration, every dated search export, the screening decisions, the extraction and appraisal sheets and the analysis code are openly available at \url{https://github.com/Guylaban/social-robots-loneliness-review}. Each study is identified by its digital object identifier (DOI).

\subsection{Eligibility criteria}

We included empirical primary studies with participants of any age in which loneliness was measured quantitatively with a validated instrument, either as an outcome (RQ1, RQ2) or as a predictor of an interaction outcome (RQ3). In practice that means the University of California, Los Angeles (UCLA) Loneliness Scale and its short forms~\cite{russell1996ucla}, or the De~Jong Gierveld scale~\cite{dejonggierveld2006item}. Social isolation, perceived social support and general well-being are related but distinct constructs and did not qualify~\cite{hawkley2010loneliness}. Randomised, quasi-experimental and single-arm pre--post designs were eligible, and reports needed at least an English abstract. Conference abstracts were eligible, but those without extractable data were not pooled. The embodiment criterion differs between questions by design. RQ1 and RQ2 require a physically embodied robot, either co-located or operated over telepresence, because those questions ask what interacting with a robot does and an on-screen agent is a different intervention. RQ3 asks whether being lonely changes how a person orients to a robot, and that disposition can be measured toward a robot the participant has only seen. We therefore admitted depicted robots for RQ3, coded whether each robot was co-present, telepresent or depicted, and tested that coding as a moderator (Section~\ref{sec:rq3}).

\subsection{Information sources and selection}

We searched nine databases (PubMed, Europe PubMed Central, Crossref, arXiv, the ACM Digital Library, IEEE~Xplore, Scopus, the Cumulative Index to Nursing and Allied Health Literature (CINAHL) Ultimate and Web of Science Core Collection). Searches were first run on 6 June 2026 and last updated on 22 July 2026, in three rounds, with no date or design filter applied at the search stage. Records were deduplicated by DOI, then screened independently by two reviewers at title and abstract and at full text, with disagreements resolved by discussion (Figure~\ref{fig:prisma}). Agreement was $\kappa=0.89$ at title and abstract, $\kappa=0.91$ at full text, and 94\% on extracted effect direction and instrument. Effects are expressed as Hedges' $g$~\cite{hedges1981distribution}, which counts the difference between two group averages in standard deviations (SDs), and were harmonised so that a negative $g$ always means less loneliness.

\input{sections_cr/fig_prisma}

\subsection{Effect measures}
\label{sec:estimand}

Each RQ1 and RQ2 study contributes exactly one $g$, so 28 studies give 28 effects. Controlled effects are between-group standardised mean differences with the small-sample correction, taken from post-treatment means where a trial reports them and from change scores where it reports those instead, and we never convert between the two, because that would require pre--post correlations these papers do not report. As a check, putting the three change-score effects~\cite{banks2008animal,robinson2013psychosocial,chen2024group} on the same scale as the others leaves the pooled estimate essentially unchanged ($g=-1.11$; Supplement~\supref{sup:derivation}). Single-arm effects are standardised pre--post changes on the baseline SD. Where several assessments are reported we take the end of the intervention period rather than a later follow-up, and measurements made after the robot was withdrawn are never pooled.

\subsection{Synthesis}
\label{sec:nopool}

Controlled and single-arm designs are never pooled, because they estimate different quantities. A controlled study estimates a between-condition effect, while a single-arm study estimates observed change that may also reflect natural recovery, repeated measurement or, where participants were recruited for being lonely, regression to the mean. We therefore report the single-arm track as change during exposure rather than as efficacy~\cite{schunemann2019grade18}. Pooled effects use a random-effects model fitted by restricted maximum likelihood (REML) with Hartung--Knapp confidence intervals (CIs)~\cite{inthout2014hartung}, which widen when studies are few and disagree. We report $I^2$ and the prediction interval, the range a new study would be expected to fall in. Single-arm variances incorporate the pre--post correlation recovered from each paper, or imputed from studies using the same instrument where no reported statistic identifies one. The recovered values and sensitivity analyses are in Supplement~\supref{sup:prepost}. For RQ3 several studies contribute more than one correlation, so we fitted a three-level model with effects nested within studies~\cite{noortgate2012three}. We tested moderators inside it, because the fact that one estimate excludes zero and another includes it is not evidence of a difference.

\subsection{Risk of bias, certainty and reporting bias}
\label{sec:appraisal}

We judged how far each study's result can be trusted with the standard tool for its design. For randomised trials that tool is version~2 of the Cochrane risk-of-bias tool (RoB~2)~\cite{sterne2019rob2}, which asks whether a result could have been distorted by the way participants were allocated, treated, followed up and measured. The Risk Of Bias In Non-randomised Studies of Interventions tool (ROBINS-I)~\cite{sterne2016robins} asks the same of studies that did not allocate participants at random, and the Mixed Methods Appraisal Tool (MMAT)~\cite{hong2018mmat} is a short checklist of methodological quality that we applied to the RQ3 studies. We then rated how much confidence each answer deserves using the Grading of Recommendations Assessment, Development and Evaluation approach (GRADE)~\cite{guyatt2008grade}, which grades a body of evidence from high to very low certainty, separately for each research question. Finally, because small studies with disappointing results are less likely to be published, we looked for signs of that within each design family rather than across them. Egger's regression~\cite{egger1997bias} and a sample-size variant suited to standardised effects~\cite{pustejovsky2019testing} test whether smaller studies report larger effects, and Begg's rank test~\cite{begg1994operating} checks for the same pattern in the ordering of the studies. Supplement~\supref{sup:grade} gives the full domain judgments.

\section{Results}
\label{sec:results}

\subsection{Studies}

Figure~\ref{fig:prisma} shows the flow from the 5{,}422 records the search returned to the studies included. Fifty-three studies met the criteria, 34 addressing efficacy or exposure and 19 addressing loneliness as a determinant of interaction. Three of the 34 also report results for RQ3~\cite{horstmann2023hey,chen2022engagement,laban2025people}. All 53 studies are listed in Supplement~\supref{sup:included}. Forty-two of the 53 enter a meta-analysis. Of these, 28 are in the design-stratified synthesis and 15 are in the RQ3 analyses, and one of them is in both~\cite{horstmann2023hey}. Reasons for post-eligibility exclusion, and the direction of the effects that could not be recovered, are in Supplement~\supref{sup:notpooled}.

\subsection{Study characteristics}
\label{sec:composition}

Tables~\supref{tab:describe} to~\supref{tab:describe3} in Supplement~\supref{sup:included} give the full characteristics of all 53 studies. The 34 intervention studies vary in robot form, setting and interaction schedule. Fifteen used a pet-like zoomorphic device~\cite{banks2008animal,bradwell2022implementing,chen2020social,chen2022engagement,chen2024group,demirag2022investigation,fogelson2021robotic,kanamori2002maintenance,kang2024companion,lim2023cognitive,robinson2013psychosocial,tan2026pilot,tkatch2020reducing,wang2025comparing,wexler2018robotic}, ten used a humanoid~\cite{chang2026robot,fields2019shall,follmann2021reducing,horstmann2023hey,laban2023building,laban2025coping,laban2025people,murayama2025evaluating,nagata2025conversational,papadopoulos2021caresses} and seven used a tabletop or other non-humanoid form~\cite{jung2025socially,kuroishi2025efficacy,lee2024exploring,lee2026effectiveness,lee2026mysterious,lei2024socially,sidner2018creating}. One used a telepresence platform~\cite{hung2025telepresence}, and one report does not describe the machine well enough to classify it~\cite{kim2023intervention}. Twelve ran in private homes~\cite{jung2025socially,kang2024companion,kim2023intervention,kuroishi2025efficacy,lee2024exploring,lee2026effectiveness,lee2026mysterious,lei2024socially,murayama2025evaluating,nagata2025conversational,sidner2018creating,tkatch2020reducing}, ten ran in residential care~\cite{banks2008animal,bradwell2022implementing,chen2020social,chen2022engagement,fields2019shall,fogelson2021robotic,hung2025telepresence,kanamori2002maintenance,papadopoulos2021caresses,robinson2013psychosocial} and four were community programmes~\cite{chang2026robot,chen2024group,lim2023cognitive,tan2026pilot}. Two ran in hospitals~\cite{demirag2022investigation,wexler2018robotic}, one ran in nursing homes and a hospital~\cite{follmann2021reducing}, one ran on a university campus~\cite{laban2025people} and one ran partly in a laboratory and partly online~\cite{horstmann2023hey}. Two reached participants at home over video~\cite{laban2023building,laban2025coping}, and one reports no setting~\cite{wang2025comparing}. Twenty-seven put a robot in the room with the person~\cite{banks2008animal,bradwell2022implementing,chang2026robot,chen2020social,chen2022engagement,chen2024group,demirag2022investigation,fields2019shall,fogelson2021robotic,jung2025socially,kanamori2002maintenance,kang2024companion,kim2023intervention,kuroishi2025efficacy,laban2025people,lee2024exploring,lee2026effectiveness,lee2026mysterious,lim2023cognitive,nagata2025conversational,papadopoulos2021caresses,robinson2013psychosocial,sidner2018creating,tan2026pilot,tkatch2020reducing,wang2025comparing,wexler2018robotic}, five delivered one over video~\cite{hung2025telepresence,horstmann2023hey,laban2023building,follmann2021reducing,laban2025coping} and two did both~\cite{murayama2025evaluating,lei2024socially}. Seventeen left the robot with the person to use as they liked~\cite{bradwell2022implementing,chen2020social,fogelson2021robotic,hung2025telepresence,jung2025socially,kang2024companion,kim2023intervention,kuroishi2025efficacy,lee2024exploring,lee2026effectiveness,lee2026mysterious,lei2024socially,murayama2025evaluating,nagata2025conversational,sidner2018creating,tkatch2020reducing,wexler2018robotic}, fifteen ran scheduled sessions~\cite{banks2008animal,chang2026robot,chen2022engagement,chen2024group,demirag2022investigation,fields2019shall,follmann2021reducing,kanamori2002maintenance,laban2023building,laban2025coping,laban2025people,lim2023cognitive,papadopoulos2021caresses,robinson2013psychosocial,tan2026pilot} and one ran a single session~\cite{horstmann2023hey}, which are different interventions~\cite{henschel2021social}; one reports no schedule~\cite{wang2025comparing}. These dimensions are strongly confounded with one another, so we do not test them as independent moderators. The evidence is also demographically narrow. Thirty-three of the 53 included studies recruited community-dwelling volunteers with no clinical indication beyond age~\cite{abubshait2022loneliness,chang2026robot,chiu2022association,dang2023lonely,dang2023social,dang2024viewing,dang2025beyond,eyssel2013loneliness,eyssel2015predictors,feng2024avoid,heck2025embodied,horstmann2023hey,huppertz2023associations,jung2023social,jung2025socially,kuhne2022social,kuroishi2025efficacy,laban2023building,laban2023opening,laban2025people,lee2024exploring,lee2026effectiveness,lei2024socially,leichtmann2025lonely,li2020role,li2020state,li2020trait,lim2023cognitive,murayama2025evaluating,penner2022germ,sidner2018creating,tan2026pilot,tkatch2020reducing}. Of the other 20, three recruited people with dementia~\cite{chen2022engagement,chen2024group,fogelson2021robotic}, three ran in care homes where some or most of the residents had dementia~\cite{bradwell2022implementing,fields2019shall,hung2025telepresence}, and one recruited people with cognitive impairment~\cite{nagata2025conversational}. Four recruited people with depression or symptoms of it~\cite{chen2020social,chen2022engagement,kang2024companion,kim2023intervention}, one of them also with dementia~\cite{chen2022engagement}. Two included hospital patients~\cite{follmann2021reducing,wexler2018robotic}, one recruited patients on haemodialysis~\cite{demirag2022investigation}, and one included people with severe disabilities~\cite{lee2026mysterious}. The other four studies in care homes did not recruit by diagnosis~\cite{banks2008animal,kanamori2002maintenance,papadopoulos2021caresses,robinson2013psychosocial}, one study recruited informal caregivers~\cite{laban2025coping}, and one recruited people with chronic loneliness~\cite{wang2025comparing}. Six of the 34 do not say what controlled the robot~\cite{banks2008animal,bradwell2022implementing,kang2024companion,tkatch2020reducing,wang2025comparing,wexler2018robotic}. Of the others, 23 robots ran on their own software~\cite{chang2026robot,chen2020social,chen2022engagement,chen2024group,demirag2022investigation,fields2019shall,fogelson2021robotic,follmann2021reducing,horstmann2023hey,jung2025socially,kanamori2002maintenance,kim2023intervention,kuroishi2025efficacy,laban2025people,lee2024exploring,lee2026effectiveness,lee2026mysterious,lim2023cognitive,nagata2025conversational,papadopoulos2021caresses,robinson2013psychosocial,sidner2018creating,tan2026pilot}, three used Wizard-of-Oz control~\cite{murayama2025evaluating,laban2023building,laban2025coping} and two used teleoperation~\cite{hung2025telepresence,lei2024socially}.
Three studies used an active comparator giving the control group comparable attention and novelty~\cite{robinson2013psychosocial,wexler2018robotic,chen2024group}, and four measured loneliness again after the robot was gone~\cite{chen2022engagement,chen2024group,demirag2022investigation,lei2024socially}. Three of the 53 studies reported emotional and social loneliness separately~\cite{chiu2022association,dang2025beyond,heck2025embodied}, and none of the three reported both a pre-treatment and a post-treatment value, because the standard instrument in the field is unidimensional~\cite{russell1996ucla}.

\subsection{RQ1: robots versus a comparator}
\label{sec:rq1}

Eleven controlled studies compared robot interaction against a comparator, which was usual care in six~\cite{papadopoulos2021caresses,lim2023cognitive,chen2022engagement,lee2026effectiveness,demirag2022investigation,chang2026robot}, a no-robot control in three~\cite{banks2008animal,murayama2025evaluating,sidner2018creating} and an alternative activity in two~\cite{robinson2013psychosocial,chen2024group}. Ten of the eleven estimates show less loneliness with the robot than with its comparator and the eleventh shows no difference~\cite{sidner2018creating}, and together they pool to $g=-1.14$, 95\% CI $[-1.71,-0.58]$, $I^2=86\%$. In plain terms, the robot groups ended about 1.1 standard deviations less lonely than their comparators on average, and most of the variation between trials reflects real differences between them rather than chance. Four further trials could not be pooled because their reports do not give the numbers needed to compute an effect (Supplement~\supref{sup:notpooled}). Two are conference abstracts without means or standard deviations, and both found less loneliness with a robotic pet than without one~\cite{wexler2018robotic,wang2025comparing}. One gives a test result for its hospital only, where patients were less lonely after video visits through a robot than after no contact, and it found no difference in its nursing homes~\cite{follmann2021reducing}. In the fourth, too few participants answered the loneliness questionnaire to give a result~\cite{bradwell2022implementing}.
The prediction interval spans $[-2.97,+0.68]$, so a new trial could plausibly find nothing. The randomised subset~\cite{banks2008animal,chen2024group,murayama2025evaluating,papadopoulos2021caresses,robinson2013psychosocial,sidner2018creating} alone gives $g=-0.84$ $[-1.63,-0.05]$ ($k=6$), which excludes zero only narrowly, and part of the larger overall figure comes from the five studies that did not randomise individual participants~\cite{chang2026robot,chen2022engagement,demirag2022investigation,lee2026effectiveness,lim2023cognitive}. Removing the two of these studies whose effects rest on the most fragile derivations~\cite{demirag2022investigation,chang2026robot} leaves $g=-0.85$ $[-1.31,-0.40]$.

\paragraph{Funnel asymmetry.} No funnel-asymmetry test reaches significance within the controlled trials. Egger's intercept is $+1.31$ ($t=+0.42$), the sample-size variant gives $t=+1.13$, and correcting for small-study effects with the precision-effect test and precision-effect estimate with standard errors (PET-PEESE)~\cite{stanley2014meta} does not shrink the estimate ($g=-1.59$). Power is limited at $k=11$, so this is an absence of detected asymmetry rather than a demonstration that none exists. In the uncontrolled deployments Begg's rank test and Egger's test disagree, so we make no directional claim about small-study bias (Supplement~\supref{sup:prepost}). The pooled decline is stable under every pre--post correlation we assumed, from $g=-0.40$ to $-0.46$.

\begin{figure}[h!]
 \centering
 \input{figures_cr/fig_forest_controlled}
\caption{The eleven controlled trials individually. Circles are scaled by precision; horizontal lines are 95\% confidence intervals. Ten estimates fall on the same side of zero and the eleventh, Sidner et al.~\cite{sidner2018creating}, lies at zero.}
 \label{fig:forest_ctrl}
\end{figure}

All eleven controlled trials could be coded for robot type. Six used a pet or zoomorphic device~\cite{banks2008animal,chen2022engagement,chen2024group,demirag2022investigation,lim2023cognitive,robinson2013psychosocial} and four ran in care homes~\cite{banks2008animal,chen2022engagement,papadopoulos2021caresses,robinson2013psychosocial}, leaving too few humanoid~\cite{chang2026robot,murayama2025evaluating,papadopoulos2021caresses} and tabletop~\cite{lee2026effectiveness,sidner2018creating} trials for a moderator analysis to mean anything. 

\subsection{RQ2: loneliness across sustained exposure}
\label{sec:rq2}

Seventeen studies followed participants through a deployment without a comparator (Figure~\ref{fig:forest_single}). Loneliness declined in 16 of 17, and together the estimates pool to $g=-0.43$ $[-0.66,-0.20]$ ($I^2=81\%$). Two studies measured loneliness at every session~\cite{laban2023building,laban2025coping} and one measured it after the first and the last session~\cite{laban2025people}, and all three found it falling as sessions accumulated ($\beta=-0.05$ to $-0.15$ per session, all $p<.001$), a within-person comparison that differences between people cannot explain. Two further deployments could not be pooled for the same reason. One reports that loneliness changed but not by how much or in which direction~\cite{tan2026pilot}. The other shows loneliness only as a graph without values~\cite{lee2026mysterious}.

None of this establishes that the robot caused the decline. One study recruited only people who scored as lonely~\cite{tkatch2020reducing}, and two recruited only people who scored high on a depression scale~\cite{chen2020social,kang2024companion}. Scores vary from one measurement to the next, so people who are recruited for a high score often score closer to the average the next time, with or without a robot~\cite{barnett2005regression}. A study can check for this by measuring loneliness more than once before it introduces the robot, and only the two studies that recruited by depression score did so.

\begin{figure}[h!]
 \centering
 \input{figures_cr/fig_forest_singlearm}
\caption{The seventeen uncontrolled deployments. Circles are scaled by precision as in Figure~\ref{fig:forest_ctrl}.
These are estimates of observed change during exposure.}
 \label{fig:forest_single}
\end{figure}

\paragraph{Amount of exposure.}

If a robot helped the way an activity programme does, more of it should help more. When we test this within each design family, we do not find it. Across the 17 uncontrolled deployments, where durations span a single session to 26 weeks, neither duration ($\beta=+0.010$, $z=+0.53$, $k=15$) nor log cumulative contact hours ($\beta=-0.042$, $z=-0.22$, $k=5$) predicts improvement. In the 11 controlled trials longer duration goes with larger reductions in loneliness, but the coefficient does not reach significance ($\beta=-0.154$, $z=-1.66$, $p=.10$), and contact hours show no association ($\beta=+0.251$, $k=9$). 

The one experimental result here concerns content rather than amount. One deployment~\cite{laban2023building} randomly assigned participants to one of two conversational frames while holding the robot, session count and session length constant. In both frames the robot asked about the same everyday topics, and in one of them the questions were set in the context of the coronavirus disease 2019 (COVID-19) pandemic, which the authors chose as the more emotional context. Framing alone moved loneliness ($\beta=0.77$, $p<.05$). Participants in the pandemic-framed condition reported feeling \emph{lonelier} than those in the general condition, so emotionally richer content is not automatically better. Separately, in the one deployment logging every interaction against outcomes over eight months~\cite{lee2026mysterious}, loneliness changed differently across groups. It fell modestly for some participants, mostly older adults and people with disabilities who used the robot a moderate amount. It stayed flat or rose for several middle-aged men who used it the \emph{most}, and their conversations often contained complaints and negative self-talk. Both point to what the interaction is like rather than how much of it there is.

\subsection{RQ3: loneliness and responses to robots}
\label{sec:rq3}

\begin{figure}[h!]
 \centering
 \input{figures_cr/fig4_rq2}
\caption{Loneliness as a determinant of interaction. The plot shows 35 effects from 15 studies, grouped by what is being predicted. A positive $r$ means that lonelier people attribute \emph{more} mind, engage \emph{more} or accept a robot \emph{more}. Circles and lines are as in Figure~\ref{fig:forest_ctrl}.}
 \label{fig:rq3}
\end{figure}

When attribution and engagement are pooled, the correlation with loneliness is $r=+0.03$ $[-0.11,+0.17]$. When the two are separated, loneliness predicts engagement ($r=+0.23$) but not attribution of mind ($r=-0.05$), and the two differ significantly ($z=2.35$, $p=.019$). The attribution estimate is an absence of association rather than a negative one, so these data do not show that lonelier people attribute \emph{less} mind. They show that lonelier people do not attribute more, although in one study they anthropomorphised the robot less~\cite{li2020trait} and in another they found it less sociable~\cite{horstmann2023hey}.

\paragraph{Real and depicted robots.} The engagement association is carried mostly by studies that showed participants a depicted robot rather than one they were with. Three studies put a working robot in the room~\cite{eyssel2015predictors,leichtmann2025lonely,li2020trait}, one used a real robot over live video~\cite{laban2023opening}, and nine showed a photograph, a recording or a description~\cite{horstmann2023hey,eyssel2013loneliness,li2020state,dang2023lonely,feng2024avoid,penner2022germ,dang2025beyond,heck2025embodied,kuhne2022social}. Among depicted robots engagement rises with loneliness ($r=+0.30$ $[+0.22,+0.37]$, $I^2=40\%$). For a co-present robot the association rests on only two studies~\cite{laban2023opening,leichtmann2025lonely}, and in both of them lonelier people engaged more ($r=+0.22$ $[+0.12,+0.32]$). Attribution shows no association with loneliness under either stimulus type, and the estimates are highly heterogeneous ($r=-0.05$, $I^2$ above $90\%$). RQ3 therefore supports a dissociation for robot depictions and does not establish that the same pattern holds during embodied interaction.

\paragraph{Acceptance of a robot.} Acceptance is neither engagement nor attribution, so we analysed it separately with the same three-level model, and it is the third list in Figure~\ref{fig:rq3}. Five studies measured whether people would accept, like or use a robot~\cite{li2020trait,kuhne2022social,chiu2022association,huppertz2023associations,horstmann2023hey}, and together they show no association with loneliness ($r=-0.06$ $[-0.20,+0.09]$; Supplement~\supref{sup:acceptance}). In two of them, lonelier people liked the robot less~\cite{li2020trait,horstmann2023hey}, and in one of the two they were also less willing to use it~\cite{li2020trait}. In the other three, loneliness was not related to acceptance~\cite{kuhne2022social,chiu2022association,huppertz2023associations}.

Seven studies have results for RQ3 that could not enter either analysis, and Supplement~\supref{sup:notpooled} gives the reason for each. Lonelier people saw less warmth and competence in a filmed robot~\cite{li2020role}, and they attributed less mind to an animal-like robot than to a human-like one~\cite{jung2023social}. Loneliness also changed how ratings of robot faces varied with how human the faces looked~\cite{abubshait2022loneliness}. In two studies, people who were made to feel socially connected saw a robot as more humanlike than a control group did, and people who were made to feel disconnected did not~\cite{dang2023social,dang2024viewing}. Lonelier students talked with a robot more about friendship and connection~\cite{laban2025people}. Among people with dementia, those who engaged more with a robot were no more or less lonely than the others~\cite{chen2022engagement}.

\subsection{Risk of bias and certainty}
\label{sec:certainty}

Certainty was Low for RQ1 and Moderate for RQ2. For RQ3 it was rated separately for four cells. Engagement with a depicted robot was Low ($k=3$), engagement with a co-present robot was Very low ($k=2$), and attribution of mind was Very low under both depicted ($k=8$) and co-present ($k=3$) stimuli. Acceptance of a robot was also Very low ($k=5$). The RQ1 rating is scoped to pet-type robots with older adults. If the conclusion is extended to humanoids, to home settings or to younger people, the rating falls to Very low. Excluding the two trials rated at high risk of bias~\cite{papadopoulos2021caresses,demirag2022investigation} moves the pooled controlled estimate from $g=-1.14$ to $g=-1.08$ ($k=9$). Supplement~\supref{sup:grade} has the summary-of-findings table, the full evidence profile and the domain judgments behind every rating.

\section{Discussion}
\label{sec:discussion}

\subsection{Answers to the research questions}

\textbf{Do social robots reduce loneliness?} On average they do in the controlled evidence, where the estimate favoured the robot in ten of eleven trials and the eleventh~\cite{sidner2018creating} found no difference, although certainty is low and the size of the reduction is not established. People also became less lonely over time in 16 of 17 uncontrolled deployments, and where loneliness was tracked session by session it kept falling (Section~\ref{sec:rq2}). These deployments could not establish that the robot caused the decline, due to the lack of a control condition, but they do suggest that interventions \emph{with} robots could have an effect over time. No study of either design found a reliable rise in loneliness with a robot, yet what the robot says can matter, because in the only experiment that compared two conversational framings~\cite{laban2023building} people reported feeling lonelier under one of them.

\textbf{Does loneliness change over time with a robot?} People do become less lonely over time with a robot, as the deployments above show. Three of these studies measured loneliness repeatedly in the same people~\cite{laban2023building,laban2025coping,laban2025people}, and it fell as the sessions went on, so the change cannot be explained by differences between people.

\textbf{Does being lonely change how people respond to a robot?} Yes, lonelier people engage more, disclosing more and seeking more closeness with the robot, but they do not attribute more mind to it, and the two associations differ. We found no association between loneliness and how much people accept a robot (Section~\ref{sec:rq3}).

\subsection{Size of the effect}

The direction of the effect is the most solid result here, and its magnitude is not established.  The confidence interval of the pooled estimate runs from $-1.71$ to $-0.58$. An intervention with the first value would be worth commissioning, and one with the second would be worth testing further (Section~\ref{sec:rq1}). 
Our controlled estimate is more favourable to robots than recent syntheses of much the same literature~\cite{mehrabi2025wired,pu2019effectiveness}. The difference follows from separating controlled and uncontrolled designs rather than pooling them. It does not come from new studies or a more generous analysis. 

\subsection{Engagement as a measure of benefit}

Deployment papers routinely offer session counts, usage minutes and retention as evidence that a system is working, and nothing in this review licenses that inference. The habit is understandable. Long-term HRI identified sustained interest as the field's central difficulty, so continuing to use a robot became the demonstration that a design had solved it~\cite{leite2013social,cross2026social}.  Across 17 deployments neither weeks nor contact hours predicts whether loneliness improved. Weeks and contact hours describe how much of the robot a study offered, not how engaged each person was, so this is not a direct test of engagement. In the one deployment that logged interactions against outcomes~\cite{lee2026mysterious}, the heaviest users were not the ones who improved. That is a claim about differences between people. Within a person loneliness does fall as sessions accumulate (Section~\ref{sec:rq2}), and the two findings are consistent, because a person may improve over their own sessions while the people who use the robot most are not the people who improve most.

The data do point to the character of the interaction, that is, to what the robot talks about, what role it is given, and whether it is construed as a companion or as an appliance. In the only study that randomised content while holding exposure fixed, the conversational frame changed loneliness~\cite{laban2023building}. 

\subsection{Differences between social robots}
\label{sec:oneintervention}

This literature is often taken to show that social robots reduce loneliness. The controlled evidence is much narrower (Section~\ref{sec:rq1}).
This is a problem of \emph{intervention identity} rather than of sampling. ``Social robot'' is a category assembled from morphology, autonomy and cultural expectation rather than from any shared mechanism~\cite{henschel2021social}, and the systems the field groups under it make different demands on a user. A PARO offers touch and does not have to hold a conversation. A humanoid talks with the person, so it also has to hold a conversation well. A tabletop robot may afford neither or both, depending on the interaction's context and demands. A telepresence robot conveys another person~\cite{hung2025telepresence}, so the user relates mainly to that person and not to the machine, although the machine remains part of the contact. These are plausibly different mechanisms, and an estimate pooled across them is an average over intervention types rather than an estimate for any one of them. Setting adds to the problem. Care homes supply staff who introduce the robot, prompt its use and structure the day around it. A robot posted to someone's flat has none of that scaffolding. The uncontrolled evidence hints that home deployments do worse, since all but one~\cite{kang2024companion} of the home estimates are small and the largest come from care homes.

\subsection{A relational-construal hypothesis}
\label{sec:model}

The review motivates a relational-construal hypothesis, set out in Figure~\ref{fig:model}. Loneliness is a discrepancy between the social relationships a person wants and those they experience as having (Section~\ref{sec:construct}). A robot can narrow that discrepancy through a relational pathway only if the interaction enters the second term, that is, only if it is counted among the relationships the person experiences as theirs. Exposure alone cannot do that, because time spent operating a device does not change what a person takes their social relationships to be. Relational construal is the role that the person assigns to the interaction, which can be relationship-like or instrumental, and it determines whether the interaction is counted among those relationships. Relational construal is distinct from anthropomorphism, which concerns whether the robot is perceived as humanlike, and from engagement, which concerns how much the robot is used. Three observations motivate the hypothesis. Loneliness falls as people interact with a robot repeatedly. Changing conversational framing at fixed dose changes loneliness~\cite{laban2023building}. Loneliness also predicts engagement, while it does not predict attributed mind. None of the three establishes construal as a mediator, and the latter two rest on one randomised content contrast and on cross-sectional evidence.
\begin{figure}[h!]
 \centering
 \input{figures_cr/fig_model}
 \caption{The relational-construal hypothesis. Solid arrows show what the review found. Dashed arrows show what the hypothesis proposes. Under the hypothesis, people choose for themselves whether and when to interact.}
 \label{fig:model}
\end{figure}
One explanation for the engagement--attribution dissociation is that loneliness raises the motivation to seek a social partner~\cite{epley2007seeing} while also heightening vigilance towards one~\cite{cacioppo2018loneliness}, producing approach without a matching increase in attributed mind.

The hypothesis makes four falsifiable predictions. First, as people interact with a robot repeatedly, their loneliness should keep falling while they come to count the robot among their relationships. It should level off once this relational construal stops changing. Second, loneliness should fall more when a robot is introduced as a companion than when the same robot is introduced as a device. The way a robot is introduced can change how people respond to it~\cite{korywestlund2016effects}, and people who meet it as a companion should be more likely to count it among their relationships. This is the prediction that would justify treating relational construal as a mediator. Third, the same amount of interaction should reduce loneliness less for people who see the robot as a device than for people who count it among their relationships.  Fourth, a robot that encourages people to contact others should reduce social loneliness more than the same robot without this encouragement. Social loneliness is the lack of a network of people~\cite{dejonggierveld2006item}, and a robot can help with that only by bringing people into contact with each other.
The same definition bounds where the hypothesis should apply. Relational construal should bear most directly on \emph{emotional} loneliness (Section~\ref{sec:construct}), because construing a robot relationally can change whether the person experiences an attachment-like relationship as available to them. We cannot test that here, because almost no study reports the subscales at all and none reports them before and after (Section~\ref{sec:composition}).

The process may also run in both directions. Loneliness can change during the interaction, and it can also affect how the interaction starts. RQ3 shows that lonelier people approach a robot more readily without attributing more mind to it, so the people with the greatest need for social connection may be the most willing to engage. Companion robots are often built for lonely people. Lonely people tend to expect contact with others to go badly and to judge others more harshly, which can make it harder for them to form close relationships~\cite{cacioppo2009perceived}. With a robot this may be different. People know that a robot is not human, and they worry less about being judged by it~\cite{laban2026sharing}. Lonely people may therefore be more willing to interact with a robot, and they may also count it among their relationships more easily.

The hypothesis is not about dosage. A robot provides the means, and people have the agency to interact with it or not as their own loneliness changes. The hope is that a robot also leads them towards other people~\cite{laban2026critical,cross2026social}, because human contact can address causes of loneliness that a robot often cannot. That is the mediating account of Section~\ref{sec:accounts}, and no included study measures that contact. We also do not know how long loneliness keeps falling. It fell over repeated sessions with a robot (Section~\ref{sec:rq2}), and our hypothesis expects it to level off at some point, but no included study tested this.

\subsection{Implications for future HRI studies}
\label{sec:settle}

Future studies should measure loneliness itself rather than social isolation, perceived support or general well-being, which are different constructs. They should report the emotional and social subscales rather than only the total, since a robot can act directly on emotional loneliness, while any effect on social loneliness has to run through the human contact the robot mediates. They should distinguish state from trait loneliness, because studies routinely manipulate one and measure the other, and they should report what participants were told the study was about, which no appraised study does. They should measure loneliness again after the robot goes, which almost no study does (Section~\ref{sec:composition}), and they should report means, SDs, cell sizes and the pre--post correlation so that others can reuse the effect. A better efficacy trial needs an active comparator supplying comparable attention and novelty, concealed allocation and independent outcome collection, and it should be powered against the randomised-only estimate rather than the pooled one (Section~\ref{sec:rq1}). Beyond that, two experiments would test the hypothesis, which nothing in this literature does. In both, people would use the robot as they like, and the study would record their loneliness, their robot use and their contact with other people throughout. The first would randomise how the robot is introduced, as a companion or as a device, and would measure relational construal repeatedly as the mediator. This would test the second prediction. It would also show whether loneliness follows the first and third predictions, although it could not show that the amount of interaction is the cause, because people would choose that amount themselves. The second would randomise whether the robot encourages contact with other people, for example by suggesting a call to a relative. This would test the fourth prediction. No validated measure of relational construal exists yet, so developing one, distinct from measures of usage and attributed mind, is the first step.

\section{Conclusion}
\label{sec:conclusion}

The central question for loneliness-focused HRI is when interacting with a robot makes a difference to a person's social life. Our analyses show that robots can reduce loneliness, while also showing why engagement, exposure and the label ``social robot'' are insufficient explanations of that effect. Systems grouped under the same label afford very different social experiences. At the same time, loneliness itself shapes how people approach robots, with greater engagement occurring without a corresponding increase in attributed mind. Loneliness is therefore an outcome of the interaction and also one of the things that shape it. These patterns motivate the relational-construal hypothesis. If loneliness reflects a discrepancy between the social relationships people want and those they experience as having, then robot interaction can narrow that discrepancy through a relational pathway only when it becomes part of the person's experienced social world. The hypothesis shifts the design problem from maximising interaction to understanding what that interaction means to the person, and it makes that claim testable by separating exposure from construal and measuring construal as a mediator of change in loneliness. The next question for HRI is what makes a person count an interaction with a robot as part of their social world.

\input{sections_cr/figure_cites}
\bibliographystyle{ACM-Reference-Format}
\balance
\bibliography{references}

\clearpage
\nobalance
\setcounter{section}{0}
\renewcommand{\thesection}{S\arabic{section}}
\renewcommand{\theHsection}{S\arabic{section}}
\section*{Supplementary material}
\input{supplement}

\end{document}

%% file: sections_cr/fig_prisma.tex
\begin{figure}[t]
\centering
\begin{tikzpicture}[
  alt={Flow diagram of the review, from 5,422 identified records to 53 included studies. Of the 5,422 records, 5,420 came from databases and 2 from reference lists and citation chasing. After duplicates were removed, 3,165 records were screened and 3,057 were excluded on title and abstract. Of 108 full texts sought, 107 were retrieved and assessed, and 54 were excluded. In 20 of these loneliness was not measured, 14 had no physically embodied robot, 8 were not primary empirical studies, 4 were conference abstracts without extractable data, 4 measured loneliness only qualitatively, 1 measured loneliness with a single item, and 3 were duplicate reports. From the 53 included studies, 28 effects were pooled for the first two research questions, and 15 studies entered the analysis of the third.},
  every node/.style={font=\scriptsize},
  box/.style={draw, rounded corners=1pt, align=flush left, inner sep=3pt,
               text width=0.40\columnwidth},
  side/.style={box, fill=black!4},
  arr/.style={-{Latex[length=1.6mm]}, semithick},
  node distance=0pt
]
\node[box] (id) {\textbf{Identified} ($n=5422$)\\
  5420 from databases, 2 by reference lists and citation chasing};
\node[box, below=5mm of id] (scr) {\textbf{Screened} ($n=3165$)\\
  after duplicate removal};
\node[box, below=5mm of scr] (ft) {\textbf{Assessed at full text} ($n=107$)\\
  108 sought, 1 not retrieved};
\node[box, below=5mm of ft] (inc) {\textbf{Included} ($n=53$)\\
  28 effects pooled for RQ1--RQ2; 15 studies for RQ3};

\node[side, right=5mm of scr] (exc1) {\textbf{Excluded} ($n=3057$)\\
  on title and abstract};
\node[side, anchor=north west] (exc2) at ([xshift=5mm]ft.north east) {\textbf{Excluded} ($n=54$)\\
  loneliness not measured (background framing only) ($n=20$);\\
  no physically embodied robot ($n=14$);\\
  not a primary empirical study ($n=8$);\\
  conference abstract without extractable data ($n=4$);\\
  loneliness measured only qualitatively ($n=4$);\\
  loneliness outcome measured with a single item ($n=1$);\\
  duplicate reports ($n=3$)};

\draw[arr] (id) -- (scr);
\draw[arr] (scr) -- (ft);
\draw[arr] (ft) -- (inc);
\draw[arr] (scr) -- (exc1);
\draw[arr] (ft) -- (ft -| exc2.west);
\end{tikzpicture}
\Description{Flow diagram of the review, from 5,422 identified records to 53 included studies. Of the 5,422 records, 5,420 came from databases and 2 from reference lists and citation chasing. After duplicates were removed, 3,165 records were screened and 3,057 were excluded on title and abstract. Of 108 full texts sought, 107 were retrieved and assessed, and 54 were excluded. In 20 of these loneliness was not measured, 14 had no physically embodied robot, 8 were not primary empirical studies, 4 were conference abstracts without extractable data, 4 measured loneliness only qualitatively, 1 measured loneliness with a single item, and 3 were duplicate reports. From the 53 included studies, 28 effects were pooled for the first two research questions, and 15 studies entered the analysis of the third.}
\caption{Flow of records through the review. Three of the full-text exclusions were duplicate
reports of studies already included rather than ineligible studies, and are counted
separately. Per-database counts and the full search strings
are in the public repository.}
\label{fig:prisma}
\end{figure}

%% file: figures_cr/fig_forest_controlled.tex
\begin{NoHyper}%
\begin{tikzpicture}[alt={Forest plot of the eleven controlled trials, ten of which favour the robot. Each row is one study, with its effect size Hedges' g as a circle and its 95\% confidence interval as a line. Values below zero mean less loneliness with the robot. From the largest reduction to the smallest, g is minus 2.50 in Demirağ 2022, minus 2.49 in Chang 2026, minus 1.71 in Chen 2024b, minus 1.54 in Banks 2008, minus 1.08 in Robinson 2013, minus 0.94 in Lim 2023, minus 0.88 in Lee 2026, minus 0.75 in Chen 2024a, minus 0.47 in Papadopoulos 2022, minus 0.14 in Murayama 2025 and plus 0.01 in Sidner 2018. The pooled estimate is minus 1.14, with a confidence interval from minus 1.71 to minus 0.58 and a prediction interval from minus 2.97 to plus 0.68. Filled circles mark the six randomised trials and open circles the other five.}]
\node[anchor=south west, inner sep=0pt, outer sep=0pt] (plot) {\includegraphics[width=\columnwidth]{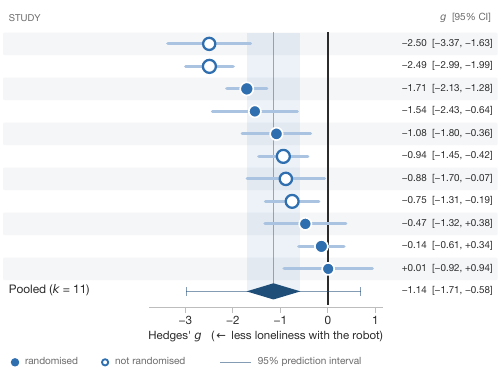}};
\begin{scope}[x={(plot.south east)}, y={(plot.north west)},
  every node/.style={anchor=west, inner sep=0pt, outer sep=0pt, text depth=0pt}]
\node[text height=3.70pt, font=\sffamily\fontsize{5.61}{6.17}\selectfont] at (0.0177,0.8826) {Demira\u{g} 2022~\cite{demirag2022investigation}};
\node[text height=3.70pt, font=\sffamily\fontsize{5.61}{6.17}\selectfont] at (0.0177,0.8223) {Chang 2026~\cite{chang2026robot}};
\node[text height=3.70pt, font=\sffamily\fontsize{5.61}{6.17}\selectfont] at (0.0177,0.7621) {Chen 2024b~\cite{chen2024group}};
\node[text height=3.70pt, font=\sffamily\fontsize{5.61}{6.17}\selectfont] at (0.0177,0.7019) {Banks 2008~\cite{banks2008animal}};
\node[text height=3.70pt, font=\sffamily\fontsize{5.61}{6.17}\selectfont] at (0.0177,0.6416) {Robinson 2013~\cite{robinson2013psychosocial}};
\node[text height=3.70pt, font=\sffamily\fontsize{5.61}{6.17}\selectfont] at (0.0177,0.5814) {Lim 2023~\cite{lim2023cognitive}};
\node[text height=3.70pt, font=\sffamily\fontsize{5.61}{6.17}\selectfont] at (0.0177,0.5212) {Lee 2026~\cite{lee2026effectiveness}};
\node[text height=3.70pt, font=\sffamily\fontsize{5.61}{6.17}\selectfont] at (0.0177,0.4610) {Chen 2024a~\cite{chen2022engagement}};
\node[text height=3.70pt, font=\sffamily\fontsize{5.61}{6.17}\selectfont] at (0.0177,0.4007) {Papadopoulos 2022~\cite{papadopoulos2021caresses}};
\node[text height=3.70pt, font=\sffamily\fontsize{5.61}{6.17}\selectfont] at (0.0177,0.3405) {Murayama 2025~\cite{murayama2025evaluating}};
\node[text height=3.70pt, font=\sffamily\fontsize{5.61}{6.17}\selectfont] at (0.0177,0.2803) {Sidner 2018~\cite{sidner2018creating}};
\end{scope}
\end{tikzpicture}%
\end{NoHyper}%
\Description{Forest plot of the eleven controlled trials, ten of which favour the robot. Each row is one study, with its effect size Hedges' g as a circle and its 95\% confidence interval as a line. Values below zero mean less loneliness with the robot. From the largest reduction to the smallest, g is minus 2.50 in Demirağ 2022, minus 2.49 in Chang 2026, minus 1.71 in Chen 2024b, minus 1.54 in Banks 2008, minus 1.08 in Robinson 2013, minus 0.94 in Lim 2023, minus 0.88 in Lee 2026, minus 0.75 in Chen 2024a, minus 0.47 in Papadopoulos 2022, minus 0.14 in Murayama 2025 and plus 0.01 in Sidner 2018. The pooled estimate is minus 1.14, with a confidence interval from minus 1.71 to minus 0.58 and a prediction interval from minus 2.97 to plus 0.68. Filled circles mark the six randomised trials and open circles the other five.}%

%% file: figures_cr/fig_forest_singlearm.tex
\begin{NoHyper}%
\begin{tikzpicture}[alt={Forest plot of the 17 uncontrolled deployments, 16 of which show a decline in loneliness. Each row is one study, with its effect size Hedges' g as a circle and its 95\% confidence interval as a line. Values below zero mean less loneliness with the robot. From the largest reduction to the smallest, g is minus 2.50 in Chen 2020, minus 1.56 in Fogelson 2022, minus 1.08 in Kanamori 2002, minus 0.75 in Kang 2024, minus 0.74 in Fields 2021, minus 0.53 in Laban 2025b, minus 0.51 in Horstmann 2023, minus 0.42 in Nagata 2025, minus 0.38 in Hung 2025, minus 0.35 in Laban 2024, minus 0.29 in Jung 2026, minus 0.29 in Laban 2025a, minus 0.21 in Lee 2024, minus 0.16 in Kim 2023, minus 0.15 in Tkatch 2021, minus 0.08 in Lei 2024 and plus 0.02 in Kuroishi 2025. The pooled estimate is minus 0.43, with a confidence interval from minus 0.66 to minus 0.20.}]
\node[anchor=south west, inner sep=0pt, outer sep=0pt] (plot) {\includegraphics[width=\columnwidth]{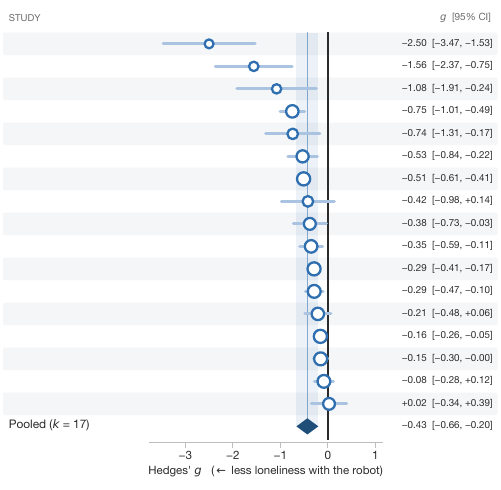}};
\begin{scope}[x={(plot.south east)}, y={(plot.north west)},
  every node/.style={anchor=west, inner sep=0pt, outer sep=0pt, text depth=0pt}]
\node[text height=3.70pt, font=\sffamily\fontsize{5.61}{6.17}\selectfont] at (0.0177,0.9103) {Chen 2020~\cite{chen2020social}};
\node[text height=3.70pt, font=\sffamily\fontsize{5.61}{6.17}\selectfont] at (0.0177,0.8643) {Fogelson 2022~\cite{fogelson2021robotic}};
\node[text height=3.70pt, font=\sffamily\fontsize{5.61}{6.17}\selectfont] at (0.0177,0.8183) {Kanamori 2002~\cite{kanamori2002maintenance}};
\node[text height=3.70pt, font=\sffamily\fontsize{5.61}{6.17}\selectfont] at (0.0177,0.7723) {Kang 2024~\cite{kang2024companion}};
\node[text height=3.70pt, font=\sffamily\fontsize{5.61}{6.17}\selectfont] at (0.0177,0.7263) {Fields 2021~\cite{fields2019shall}};
\node[text height=3.70pt, font=\sffamily\fontsize{5.61}{6.17}\selectfont] at (0.0177,0.6803) {Laban 2025b~\cite{laban2025people}};
\node[text height=3.70pt, font=\sffamily\fontsize{5.61}{6.17}\selectfont] at (0.0177,0.6343) {Horstmann 2023~\cite{horstmann2023hey}};
\node[text height=3.70pt, font=\sffamily\fontsize{5.61}{6.17}\selectfont] at (0.0177,0.5883) {Nagata 2025~\cite{nagata2025conversational}};
\node[text height=3.70pt, font=\sffamily\fontsize{5.61}{6.17}\selectfont] at (0.0177,0.5422) {Hung 2025~\cite{hung2025telepresence}};
\node[text height=3.70pt, font=\sffamily\fontsize{5.61}{6.17}\selectfont] at (0.0177,0.4962) {Laban 2024~\cite{laban2023building}};
\node[text height=3.70pt, font=\sffamily\fontsize{5.61}{6.17}\selectfont] at (0.0177,0.4502) {Jung 2026~\cite{jung2025socially}};
\node[text height=3.70pt, font=\sffamily\fontsize{5.61}{6.17}\selectfont] at (0.0177,0.4042) {Laban 2025a~\cite{laban2025coping}};
\node[text height=3.70pt, font=\sffamily\fontsize{5.61}{6.17}\selectfont] at (0.0177,0.3582) {Lee 2024~\cite{lee2024exploring}};
\node[text height=3.70pt, font=\sffamily\fontsize{5.61}{6.17}\selectfont] at (0.0177,0.3122) {Kim 2023~\cite{kim2023intervention}};
\node[text height=3.70pt, font=\sffamily\fontsize{5.61}{6.17}\selectfont] at (0.0177,0.2662) {Tkatch 2021~\cite{tkatch2020reducing}};
\node[text height=3.70pt, font=\sffamily\fontsize{5.61}{6.17}\selectfont] at (0.0177,0.2202) {Lei 2024~\cite{lei2024socially}};
\node[text height=3.70pt, font=\sffamily\fontsize{5.61}{6.17}\selectfont] at (0.0177,0.1742) {Kuroishi 2025~\cite{kuroishi2025efficacy}};
\end{scope}
\end{tikzpicture}%
\end{NoHyper}%
\Description{Forest plot of the 17 uncontrolled deployments, 16 of which show a decline in loneliness. Each row is one study, with its effect size Hedges' g as a circle and its 95\% confidence interval as a line. Values below zero mean less loneliness with the robot. From the largest reduction to the smallest, g is minus 2.50 in Chen 2020, minus 1.56 in Fogelson 2022, minus 1.08 in Kanamori 2002, minus 0.75 in Kang 2024, minus 0.74 in Fields 2021, minus 0.53 in Laban 2025b, minus 0.51 in Horstmann 2023, minus 0.42 in Nagata 2025, minus 0.38 in Hung 2025, minus 0.35 in Laban 2024, minus 0.29 in Jung 2026, minus 0.29 in Laban 2025a, minus 0.21 in Lee 2024, minus 0.16 in Kim 2023, minus 0.15 in Tkatch 2021, minus 0.08 in Lei 2024 and plus 0.02 in Kuroishi 2025. The pooled estimate is minus 0.43, with a confidence interval from minus 0.66 to minus 0.20.}%

%% file: figures_cr/fig4_rq2.tex
\begin{NoHyper}%
\begin{tikzpicture}[alt={Forest plot of the correlations of loneliness with attribution of mind, engagement and acceptance. Each row is one study, with its correlation r as a circle and its 95\% confidence interval as a line. Values above zero mean that lonelier people attribute, engage or accept more. For attribution of mind, the correlations of 10 studies range from minus 0.32 to plus 0.44 and pool to minus 0.05, with a confidence interval from minus 0.19 to plus 0.08. For engagement, the correlations of 5 studies range from plus 0.18 to plus 0.35 and pool to plus 0.23, with a confidence interval from plus 0.02 to plus 0.42. For acceptance, the correlations of 5 studies range from minus 0.23 to plus 0.11 and pool to minus 0.06, with a confidence interval from minus 0.20 to plus 0.09. Filled circles mark trait loneliness and open circles mark state loneliness.}]
\node[anchor=south west, inner sep=0pt, outer sep=0pt] (plot) {\includegraphics[width=\columnwidth]{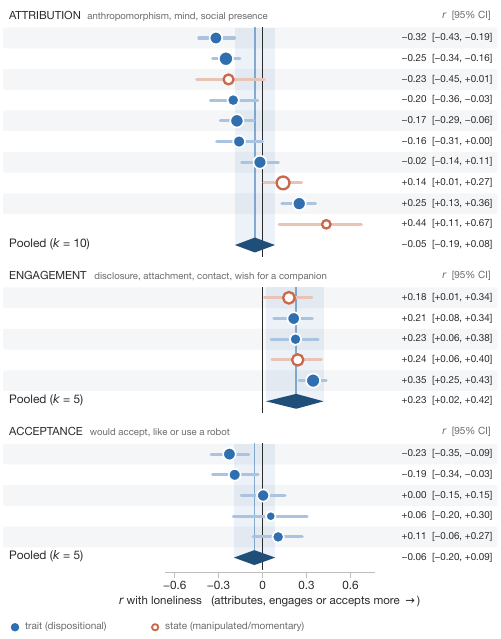}};
\begin{scope}[x={(plot.south east)}, y={(plot.north west)},
  every node/.style={anchor=west, inner sep=0pt, outer sep=0pt, text depth=0pt}]
\node[text height=3.63pt, font=\sffamily\fontsize{5.50}{6.05}\selectfont] at (0.0184,0.9404) {Li 2020 (trait) ($n$=212)~\cite{li2020trait}};
\node[text height=3.63pt, font=\sffamily\fontsize{5.50}{6.05}\selectfont] at (0.0184,0.9080) {Dang 2023 ($n$=397)~\cite{dang2023lonely}};
\node[text height=3.63pt, font=\sffamily\fontsize{5.50}{6.05}\selectfont] at (0.0184,0.8756) {Eyssel 2015 ($n$=66)~\cite{eyssel2015predictors}};
\node[text height=3.63pt, font=\sffamily\fontsize{5.50}{6.05}\selectfont] at (0.0184,0.8432) {Penner 2022 ($n$=138)~\cite{penner2022germ}};
\node[text height=3.63pt, font=\sffamily\fontsize{5.50}{6.05}\selectfont] at (0.0184,0.8108) {Feng 2025 ($n$=273)~\cite{feng2024avoid}};
\node[text height=3.63pt, font=\sffamily\fontsize{5.50}{6.05}\selectfont] at (0.0184,0.7783) {Horstmann 2023 ($n$=150)~\cite{horstmann2023hey}};
\node[text height=3.63pt, font=\sffamily\fontsize{5.50}{6.05}\selectfont] at (0.0184,0.7459) {Heck 2025 ($n$=245)~\cite{heck2025embodied}};
\node[text height=3.63pt, font=\sffamily\fontsize{5.50}{6.05}\selectfont] at (0.0184,0.7135) {Li 2020 (primed) ($n$=224)~\cite{li2020state}};
\node[text height=3.63pt, font=\sffamily\fontsize{5.50}{6.05}\selectfont] at (0.0184,0.6811) {Leichtmann 2025 ($n$=259)~\cite{leichtmann2025lonely}};
\node[text height=3.63pt, font=\sffamily\fontsize{5.50}{6.05}\selectfont] at (0.0184,0.6487) {Eyssel 2013 ($n$=34)~\cite{eyssel2013loneliness}};
\node[text height=3.63pt, font=\sffamily\fontsize{5.50}{6.05}\selectfont] at (0.0184,0.5336) {Penner 2022 ($n$=138)~\cite{penner2022germ}};
\node[text height=3.63pt, font=\sffamily\fontsize{5.50}{6.05}\selectfont] at (0.0184,0.5012) {Leichtmann 2025 ($n$=205)~\cite{leichtmann2025lonely}};
\node[text height=3.63pt, font=\sffamily\fontsize{5.50}{6.05}\selectfont] at (0.0184,0.4687) {K\"uhne 2022 ($n$=135)~\cite{kuhne2022social}};
\node[text height=3.63pt, font=\sffamily\fontsize{5.50}{6.05}\selectfont] at (0.0184,0.4363) {Laban 2023 ($n$=39)~\cite{laban2023opening}};
\node[text height=3.63pt, font=\sffamily\fontsize{5.50}{6.05}\selectfont] at (0.0184,0.4039) {Dang 2025 ($n$=360)~\cite{dang2025beyond}};
\node[text height=3.63pt, font=\sffamily\fontsize{5.50}{6.05}\selectfont] at (0.0184,0.2888) {Li 2020 (trait) ($n$=212)~\cite{li2020trait}};
\node[text height=3.63pt, font=\sffamily\fontsize{5.50}{6.05}\selectfont] at (0.0184,0.2564) {Horstmann 2023 ($n$=150)~\cite{horstmann2023hey}};
\node[text height=3.63pt, font=\sffamily\fontsize{5.50}{6.05}\selectfont] at (0.0184,0.2240) {Chiu 2022 ($n$=173)~\cite{chiu2022association}};
\node[text height=3.63pt, font=\sffamily\fontsize{5.50}{6.05}\selectfont] at (0.0184,0.1915) {Huppertz 2023 ($n$=61)~\cite{huppertz2023associations}};
\node[text height=3.63pt, font=\sffamily\fontsize{5.50}{6.05}\selectfont] at (0.0184,0.1591) {K\"uhne 2022 ($n$=135)~\cite{kuhne2022social}};
\end{scope}
\end{tikzpicture}%
\end{NoHyper}%
\Description{Forest plot of the correlations of loneliness with attribution of mind, engagement and acceptance. Each row is one study, with its correlation r as a circle and its 95\% confidence interval as a line. Values above zero mean that lonelier people attribute, engage or accept more. For attribution of mind, the correlations of 10 studies range from minus 0.32 to plus 0.44 and pool to minus 0.05, with a confidence interval from minus 0.19 to plus 0.08. For engagement, the correlations of 5 studies range from plus 0.18 to plus 0.35 and pool to plus 0.23, with a confidence interval from plus 0.02 to plus 0.42. For acceptance, the correlations of 5 studies range from minus 0.23 to plus 0.11 and pool to minus 0.06, with a confidence interval from minus 0.20 to plus 0.09. Filled circles mark trait loneliness and open circles mark state loneliness.}%

%% file: figures_cr/fig_model.tex
\definecolor{modelblue}{HTML}{1F4E79}%
\begin{tikzpicture}[
  alt={Diagram of the relational-construal hypothesis, which links interaction with a robot to loneliness. On the left are robot interaction against a comparator and repeated interaction over time. On the right is loneliness, the gap between wanted and experienced relationships. Solid arrows show what the review found. Robot interaction leads to less loneliness than a comparator, loneliness falls over repeated interaction, and lonelier people engage more. Dashed arrows show what the hypothesis proposes. One path leads from robot interaction to relational construal, which is whether the robot counts as a relationship, and from there to loneliness. The other path runs in both directions between repeated interaction, human contact and loneliness.},
  concept/.style={draw, line width=0.5pt, align=center, inner xsep=2pt, inner ysep=2pt, font=\footnotesize},
  seen/.style={concept, fill=modelblue!9, text width=2.55cm, minimum height=0.95cm},
  found/.style={-{Latex[length=1.7mm]}, line width=0.8pt, shorten >=2pt, shorten <=2pt, modelblue},
  proposed/.style={-{Latex[length=1.7mm]}, line width=0.6pt, densely dashed, shorten >=2pt},
  note/.style={font=\scriptsize\itshape, text=black, align=center, inner sep=1.5pt}
]
\coordinate (L) at (-0.5\columnwidth+0.5pt,0);
\coordinate (R) at (0.5\columnwidth-0.5pt,0);
\node[seen, anchor=south west] (one) at ([xshift=3pt,yshift=2.5pt]L)
  {\strut\textbf{Robot interaction}\\ against a comparator\strut};
\node[seen, anchor=north west] (two) at ([xshift=3pt,yshift=-2.5pt]L)
  {\strut\textbf{Repeated interaction}\\ over time\strut};
\draw[black!45, line width=0.5pt] ([shift={(-3pt,3pt)}]one.north west) rectangle ([shift={(3pt,-3pt)}]two.south east);
\node[seen, text width=2.05cm, anchor=east, minimum height=2.28cm] (lon) at (R)
  {\strut\textbf{Loneliness}\\ gap between wanted and\\ experienced relationships\strut};
\node[concept, text width=5.0cm] (con) at (0,1.9)
  {\strut\textbf{Relational construal}\\ does the robot count as a relationship?\strut};
\node[concept, text width=5.0cm] (hum) at (0,-2.05)
  {\strut\textbf{Human contact}\\ does the robot lead to other people?\\ does a lack of people affect robot interaction?\strut};
\draw[found] ([xshift=3pt]one.east) -- node[note, above] {less loneliness (RQ1)} (one.east -| lon.west);
\draw[found] (0,0 -| lon.west) -- node[note, above] {lonelier people engage more (RQ3)} ([xshift=3pt]0,0 -| two.east);
\draw[found] ([xshift=3pt]two.east) -- node[note, below] {loneliness falls (RQ2)} (two.east -| lon.west);
\draw[proposed] ([shift={(-18pt,3pt)}]one.north) |- (con.west);
\draw[proposed] (con.east) -| ([xshift=18pt]lon.north);
\draw[proposed, {Latex[length=1.7mm]}-{Latex[length=1.7mm]}, shorten <=2pt] ([shift={(-18pt,-3pt)}]two.south) |- (hum.west);
\draw[proposed, {Latex[length=1.7mm]}-{Latex[length=1.7mm]}, shorten <=2pt] (hum.east) -| ([xshift=18pt]lon.south);
\end{tikzpicture}%
\Description{Diagram of the relational-construal hypothesis, which links interaction with a robot to loneliness. On the left are robot interaction against a comparator and repeated interaction over time. On the right is loneliness, the gap between wanted and experienced relationships. Solid arrows show what the review found. Robot interaction leads to less loneliness than a comparator, loneliness falls over repeated interaction, and lonelier people engage more. Dashed arrows show what the hypothesis proposes. One path leads from robot interaction to relational construal, which is whether the robot counts as a relationship, and from there to loneliness. The other path runs in both directions between repeated interaction, human contact and loneliness.}%

%% file: sections_cr/figure_cites.tex
\nocite{abubshait2022loneliness,banks2008animal,bradwell2022implementing,chang2026robot,chen2020social,chen2022engagement,chen2024group,chiu2022association,dang2023lonely,dang2023social,dang2024viewing,dang2025beyond,demirag2022investigation,eyssel2013loneliness,eyssel2015predictors,feng2024avoid,fields2019shall,fogelson2021robotic,follmann2021reducing,heck2025embodied,horstmann2023hey,hung2025telepresence,huppertz2023associations,jung2023social,jung2025socially,kanamori2002maintenance,kang2024companion,kim2023intervention,kosinski2025exploring,kuhne2022social,kuroishi2025efficacy,laban2023building,laban2023opening,laban2025coping,laban2025people,lee2024exploring,lee2026effectiveness,lee2026mysterious,lei2024socially,leichtmann2025lonely,li2020role,li2020state,li2020trait,lim2023cognitive,murayama2025evaluating,nagata2025conversational,papadopoulos2021caresses,penner2022germ,robinson2013psychosocial,sidner2018creating,tan2026pilot,tkatch2020reducing,wang2025comparing,wexler2018robotic}

%% file: supplement.tex
\noindent
This supplement documents the review corpus and the data extracted from it. It contains the certainty ratings, the studies contributing each effect estimate, the eligible studies that could not be pooled and why, the pre--post correlations recovered from the source papers, the derivation of each effect, the risk-of-bias judgments for each study, the list of included studies, and the analysis of acceptance.

\paragraph{Abbreviations.} This supplement uses the abbreviations AI (artificial intelligence), AKO (Ando--Osada--Kodama Loneliness Scale), ANCOVA (analysis of covariance), ANOVA (analysis of variance), CI (confidence interval), GEE (generalised estimating equations), GRADE (Grading of Recommendations Assessment, Development and Evaluation), IQR (interquartile range), MMAT (Mixed Methods Appraisal Tool), RCT (randomised controlled trial), RoB~2 (version~2 of the Cochrane risk-of-bias tool), ROBINS-I (Risk Of Bias In Non-randomised Studies of Interventions), RQ (research question), SD (standard deviation), SE (standard error), SMD (standardised mean difference), STAM-14 (14-item Senior Technology Acceptance Model), UCLA (University of California, Los Angeles), UK (United Kingdom), USA (United States of America) and WoZ (Wizard of Oz). UCLA, UCLA-LS, ULS and RULS (Revised UCLA Loneliness Scale) all refer to versions of the UCLA Loneliness Scale, and a number after the name gives the number of items.

\section{Certainty of the evidence (GRADE)}
\label{sup:grade}
The first table gives the finding and the certainty rating for each question. The second and third give the domain-by-domain basis for every one of those ratings.
\input{sections_cr/table_sof}
\input{sections_cr/table_grade}

\clearpage
\section{Studies contributing an effect estimate}
\label{sup:studies}
\input{sections_cr/table_studies}

\section{Eligible but not meta-analysed}
\label{sup:notpooled}
Fifty-three studies met the eligibility criteria and 42 contribute to a pooled estimate. The 11 that do not are listed here with the reason.

\input{sections_cr/table_notpooled}

Two more studies are in the RQ1 and RQ2 syntheses, but their results for RQ3 could not be pooled. Chen et al.~\cite{chen2022engagement} divided the 26 people who had a PARO into those who engaged with it more and those who engaged less, and report that the two groups did not differ in loneliness. The accepted manuscript that we read does not include the table with the values. Laban et al.~\cite{laban2025people} sorted 560 disclosures of 21 students into six topics and compared loneliness between the topics ($\chi^2(5)=18.79$, $p=.002$). The test compares the disclosures, and the paper reports no correlation, so we could not pool the result.

\section{Pre--post correlations recovered from the source papers}
\label{sup:prepost}
\input{sections_cr/prepost_note}

\clearpage
\section{How each effect was derived}
\label{sup:derivation}
Three of the eleven controlled effects~\cite{banks2008animal,robinson2013psychosocial,chen2024group} are differences in change scores standardised by the standard deviation of change, while the other eight are standardised by a final-score or a baseline standard deviation. The two kinds of effect are not on the same scale~\cite{deeks2026analysing}. All three papers report baseline standard deviations, so Table~\ref{tab:restandardised} re-expresses each of the three as the difference in change divided by the pooled baseline standard deviation~\cite{morris2008estimating}, with the same small-sample correction, and repeats the pooled analysis.
\input{sections_cr/table_restandardised}

\input{sections_cr/table_derivation}

\clearpage
\section{Risk of bias, per study}
\label{sup:appraisal}
\input{sections_cr/table_rob}

\clearpage
\section{Included studies}
\label{sup:included}
\input{sections_cr/included_studies}
\input{sections_cr/table_describe}

\section{Loneliness and acceptance of a robot}
\label{sup:acceptance}
Five studies measured whether people would accept, like or use a robot. Acceptance is neither engagement with a robot nor attribution of mind to it, so these correlations are not in the RQ3 model. We pooled them separately in Table~\ref{tab:acceptance}, and we added this analysis after the review was registered. We did not use intentions to buy a robot. K\"uhne et al.~\cite{kuhne2022social} also asked whether people would want a robot as a companion, a friend or a partner, and those answers count as engagement in the RQ3 model. Horstmann~\cite{horstmann2023hey} measured how much people liked the robot, which counts as acceptance, and how sociable they found it, which counts as attribution in the RQ3 model. That paper used two loneliness scales and prints only the correlations that were significant.

The result does not depend on any single study. When we leave out any one of the five, the interval still includes zero. Without Li et al.~\cite{li2020trait}, which found the strongest negative association, the pooled correlation is $r=0.00$ $[-0.14,+0.14]$. When each study contributes one value, it is $r=-0.06$ $[-0.25,+0.13]$.
\input{sections_cr/table_acceptance}

%% file: sections_cr/table_sof.tex
\begin{table}[t]
\caption{Summary of findings. Certainty is rated with GRADE~\cite{guyatt2008grade}; the evidence profile that follows gives the basis
for every domain judgment. A rating of ``Low'' means that a benefit is supported and its size is not established. It does not mean that evidence is absent. Non-randomised evidence appraised with ROBINS-I starts at
High rather than Low, following GRADE guideline 18~\cite{schunemann2019grade18}.}
\label{tab:sof}
\small
\setlength{\tabcolsep}{3.5pt}
\begin{tabular}{@{}p{0.15\columnwidth}p{0.155\columnwidth}p{0.40\columnwidth}p{0.105\columnwidth}@{}}
\toprule
Question & Evidence & Estimate & Certainty \\
\midrule
\textbf{RQ1}\newline \footnotesize efficacy & 11 trials & $g=-1.14$ [$-1.71$, $-0.58$] & \textbf{Low} \\
\multicolumn{4}{@{}p{0.96\columnwidth}@{}}{\footnotesize \emph{Main limitations:} Unreported allocation concealment and non-random allocation; $I^2=86\%$; the randomised subset alone gives $-0.84$. Rated for pet-type robots with older adults; for humanoids, homes or younger people certainty is Very low} \\[3pt]
\textbf{RQ2}\newline \footnotesize exposure & 17 deployments & $g=-0.43$ [$-0.66$, $-0.20$] & \textbf{Moderate} \\
\multicolumn{4}{@{}p{0.96\columnwidth}@{}}{\footnotesize \emph{Main limitations:} No comparator, so the change is observed rather than attributed; $I^2=81\%$, and the prediction interval crosses zero} \\[3pt]
\textbf{RQ3}\newline \footnotesize engagement, depicted robot & 4 eff / 3 studies & $r=+0.30$ [$+0.22$, $+0.37$] & \textbf{Low} \\
\multicolumn{4}{@{}p{0.96\columnwidth}@{}}{\footnotesize \emph{Main limitations:} Depicted robots; consistent ($I^2=40\%$) and precise, but a determinant that cannot be randomised caps certainty at Low} \\[3pt]
\textbf{RQ3}\newline \footnotesize engagement, co-present robot & 2 studies & $r=+0.22$ [$+0.12$, $+0.32$] & \textbf{Very low} \\
\multicolumn{4}{@{}p{0.96\columnwidth}@{}}{\footnotesize \emph{Main limitations:} Only two studies measured engagement with a real robot, and one of them has 39 participants} \\[3pt]
\textbf{RQ3}\newline \footnotesize attribution, depicted robot & 8 studies & CI [$-0.20$, $+0.08$] & \textbf{Very low} \\
\multicolumn{4}{@{}p{0.96\columnwidth}@{}}{\footnotesize \emph{Main limitations:} A heterogeneous null ($I^2=92\%$); loneliness does not raise attributed mind, even for depictions} \\[3pt]
\textbf{RQ3}\newline \footnotesize attribution, co-present robot & 3 studies & $r=-0.14$ [$-0.37$, $+0.11$] & \textbf{Very low} \\
\multicolumn{4}{@{}p{0.96\columnwidth}@{}}{\footnotesize \emph{Main limitations:} Also a heterogeneous null ($I^2=92\%$); splitting by stimulus does not change this, and the finding is the contrast with engagement with depicted robots} \\[3pt]
\textbf{RQ3}\newline \footnotesize acceptance & 5 studies & $r=-0.06$ [$-0.20$, $+0.09$] & \textbf{Very low} \\
\multicolumn{4}{@{}p{0.96\columnwidth}@{}}{\footnotesize \emph{Main limitations:} The studies disagree ($I^2=75\%$); lonelier people accepted the robot less in two studies and not in the other three} \\
\bottomrule
\end{tabular}
\end{table}

%% file: sections_cr/table_grade.tex
\begin{table*}[t]
\caption{GRADE evidence profile for the two intervention tracks. Each is rated separately because the two answer different questions. Both start at High. Downgrades are shown with the evidence behind them; a domain rated 0 was assessed and not downgraded, which is not the same as unassessed.}
\label{tab:grade}
\small
\begin{tabular}{p{0.17\textwidth}p{0.11\textwidth}p{0.055\textwidth}p{0.53\textwidth}c}
\toprule
Evidence & Domain & Rating & Basis & Certainty \\
\midrule
\multirow{5}{=}{\textbf{RQ1 -- efficacy}\\[2pt]\footnotesize Controlled designs, $k=11$, $g=-1.14$ [$-1.71$, $-0.58$]} & Risk of bias & $-1$ & The risk of bias is serious, but not because the outcome is self-reported. Loneliness is a subjective experience with no non-self-report gold standard, so a validated self-report instrument is the correct measurement; rating every study down for using one would describe the construct rather than the studies. A self-report can be distorted by demand, and demand needs the participant to know the aim. No study in the pool reports telling participants the robot was there to reduce loneliness, so that threat is unevidenced throughout. Appraised on that basis, 5 of the 7 randomised trials are at some concerns and 2 are at high risk on other grounds, and the pooled estimate holds when those 2 are removed ($-1.08$, $k=9$). The downgrade rests instead on study conduct, namely allocation concealment unreported in 6 of 7 randomised trials, non-random allocation in 3 of the 4 quasi-experimental studies, and selective reporting in 2. The rating is serious rather than very serious, since these are unclear-reporting rather than demonstrated failures and ten of the eleven estimates favour the robot while the eleventh shows no difference. & \multirow{5}{*}{\textbf{Low}} \\
 & Inconsistency & $-1$ & Serious. $I^2=86\%$, $\tau=0.77$, and the 95\% prediction interval [$-2.97$, $+0.68$] crosses zero, so a new trial could plausibly find nothing. &  \\
 & Indirectness & 0 & Indirectness is not downgraded \emph{for the question this rating answers}, which is scoped to the evidence and asks whether pet-type robots reduce loneliness in older adults, many of them in residential care. Populations, interventions and outcome match that question directly. Six of the 11 trials used a zoomorphic device and 4 of the 11 ran in care homes. Extending the estimate to humanoid platforms, to private homes, or to younger populations adds \emph{serious} indirectness, taking certainty for that broader claim to Very low, as the main paper states. &  \\
 & Imprecision & 0 & Not downgraded. The confidence interval excludes the null and the effect is large. Heterogeneity is rated under inconsistency. &  \\
 & Publication bias & 0 & Not downgraded. We tested for it with Egger's test on SE~\cite{egger1997bias} ($t=+0.42$), Egger's test on $1/\sqrt{N}$~\cite{pustejovsky2019testing} ($t=+1.13$) and Begg's rank test~\cite{begg1994operating} ($\tau=+0.09$, $p=.76$), and no diagnostic shows asymmetry. &  \\
\midrule
\multirow{5}{=}{\textbf{RQ2 -- exposure}\\[2pt]\footnotesize Single-arm designs, $k=17$, $g=-0.43$ [$-0.66$, $-0.20$]} & Risk of bias & $-1$ & The risk of bias is serious, and the rating rests on study conduct rather than on self-report or on the missing comparator. Self-report is the correct measurement for a subjective construct, and the missing comparator does not lower the rating, because this track reports observed change rather than efficacy. The rating is lowered because 11 of the 17 studies carry a serious concern in selection into the study, missing data or selective reporting, and in some the outcome was collected by whoever ran the sessions. The 6 with no such concern include all three preregistered repeated-measures studies. The risk of bias is not rated very serious. Six studies measure the outcome on more than two occasions and three measure it on ten occasions across five weeks; three are preregistered; one collects its baseline a week before the first interaction and another runs an eight-week no-intervention observation phase; and in two the interaction content is randomly allocated across sessions. Removing the single study at critical risk moves the pooled estimate from $-0.43$ to $-0.41$. & \multirow{5}{*}{\textbf{Moderate}} \\
 & Inconsistency & 0 & Inconsistency is not downgraded. This track reports the direction of observed change during exposure, not its size, and 16 of 17 studies show a decline. GRADE permits not rating down when studies agree in direction and the conclusion holds across the range, which it does here. $I^2=81\%$ reflects spread in magnitude, and the prediction interval [$-1.11$, $+0.24$] crosses zero, so a new deployment could observe no change. RQ1 is downgraded for inconsistency because its answer depends on the size of the effect. &  \\
 & Indirectness & 0 & Not downgraded. This track is reported as observed change during exposure, not as efficacy, so the estimand matches the question asked of it. &  \\
 & Imprecision & 0 & Not downgraded; the interval excludes the null. &  \\
 & Publication bias & 0 & Undetermined rather than absent. Egger's test moves between $p=.02$ and $p=.24$ depending on the assumed pre-post correlation, because 7 of 17 studies do not report enough to reconstruct their own precision. The domain is not downgraded, because the evidence does not support a judgment either way. &  \\
\bottomrule
\end{tabular}
\end{table*}

\begin{table*}[t]
\caption{GRADE evidence profile for RQ3, rated separately for each of the four construct-by-stimulus cells and for acceptance of a robot. The conventions are those of the preceding table.}
\label{tab:grade3}
\small
\begin{tabular}{p{0.17\textwidth}p{0.11\textwidth}p{0.055\textwidth}p{0.53\textwidth}c}
\toprule
Evidence & Domain & Rating & Basis & Certainty \\
\midrule
\multirow{5}{=}{\textbf{RQ3 -- engagement, depicted robot}\\[2pt]\footnotesize Loneliness $\to$ engagement with a \emph{depicted} robot (picture, video or description); 4 effects, 3 studies, $r=+0.30$ [$+0.22$, $+0.37$]} & Risk of bias & 0 & Not serious for this estimate. Loneliness is measured with validated scales; the samples are large online panels, a generalisation limit but not a bias in a within-sample association; and only 1 of the 4 effects comes from a study that primed loneliness, so demand is unlikely to explain this association. & \multirow{5}{*}{\textbf{Low}} \\
 & Indirectness & 0 & Not downgraded. This row is scoped to depicted robots, so a depiction is the stimulus the question asks about, not a stand-in for it. The next row covers the association for a robot that the person is with, where only two studies exist. &  \\
 & Inconsistency & 0 & Not downgraded: $I^2=40\%$ and the interval lies wholly above zero, so the three studies agree in direction and rough size. &  \\
 & Imprecision & 0 & Not downgraded: the interval [$+0.22$, $+0.37$] excludes the null. The base is narrow (3 studies), and the certainty cannot in any case exceed Low, the ceiling for a determinant that cannot be randomised. &  \\
 & Publication bias & 0 & Not assessable at $k=4$. &  \\
\midrule
\multirow{5}{=}{\textbf{RQ3 -- engagement, co-present robot}\\[2pt]\footnotesize Loneliness $\to$ engagement with a \emph{co-present} robot; 2 studies (Laban 2023, Leichtmann 2025), $r=+0.22$ [$+0.12$, $+0.32$]} & Risk of bias & 0 & Not downgraded. Both studies measure loneliness with a validated scale and observe engagement as behaviour, namely how long people spoke to the robot and whether they touched the glass in front of it. The samples are convenience samples, which limits generalisation. & \multirow{5}{*}{\textbf{Very low}} \\
 & Indirectness & 0 & Not downgraded: the stimulus is a real robot. &  \\
 & Inconsistency & 0 & Not downgraded: both studies point the same way and $I^2=0\%$, although two studies say little about consistency. &  \\
 & Imprecision & $-1$ & Serious. The interval excludes the null, but it rests on only two studies, and one of them has 39 participants. &  \\
 & Publication bias & 0 & Not assessable at $k=2$. &  \\
\midrule
\multirow{5}{=}{\textbf{RQ3 -- attribution, depicted robot}\\[2pt]\footnotesize Loneliness $\to$ attribution of mind with a \emph{depicted} robot; 8 studies, 95\% CI [$-0.20$, $+0.08$] (spans zero)} & Risk of bias & $-1$ & Serious. The studies drew on convenience and paid-panel samples, and 3 of the 8 primed loneliness before an unblinded, same-session report, so demand could have influenced the answers in those experiments. & \multirow{5}{*}{\textbf{Very low}} \\
 & Indirectness & 0 & Not downgraded: for this cell the depiction is the stimulus asked about. &  \\
 & Inconsistency & $-1$ & Serious. $I^2=92\%$; the effects range from clearly negative to clearly positive with wide, overlapping intervals. &  \\
 & Imprecision & 0 & Not separately downgraded: the finding is an absence of association, not an imprecise positive one. &  \\
 & Publication bias & 0 & Not assessable within cell at this $k$. &  \\
\midrule
\multirow{5}{=}{\textbf{RQ3 -- attribution, co-present robot}\\[2pt]\footnotesize Loneliness $\to$ attribution of mind with a \emph{co-present} robot; 3 studies, $r=-0.14$ [$-0.37$, $+0.11$]} & Risk of bias & $-1$ & Serious. The three studies come from convenience and field samples; measurement is a strength, but selection is uncontrolled and each study moves the estimate. & \multirow{5}{*}{\textbf{Very low}} \\
 & Indirectness & 0 & Not downgraded: the stimulus is a real robot. &  \\
 & Inconsistency & $-1$ & Serious. $I^2=92\%$, and the interval spans zero, so it neither agrees with the depicted engagement effect nor rules a small association out. &  \\
 & Imprecision & 0 & Not separately downgraded: the finding is an absence of association. &  \\
 & Publication bias & 0 & Not assessable within cell at this $k$. &  \\
\midrule
\multirow{5}{=}{\textbf{RQ3 -- acceptance}\\[2pt]\footnotesize Loneliness $\to$ acceptance of a robot; 10 effects, 5 studies, $r=-0.06$ [$-0.20$, $+0.09$]} & Risk of bias & $-1$ & Serious. All five studies drew on convenience samples, so selection is uncontrolled, and one of them prints only the correlations that were significant. & \multirow{5}{*}{\textbf{Very low}} \\
 & Indirectness & 0 & Not downgraded. The row covers what people say about a robot that they have not used themselves, which is what all five studies measured. &  \\
 & Inconsistency & $-1$ & Serious. $I^2=75\%$. Lonelier people accepted the robot less in two studies, and the other three studies found no association. &  \\
 & Imprecision & 0 & Not separately downgraded: the finding is an absence of association. &  \\
 & Publication bias & 0 & Not assessable at $k=5$. &  \\
\bottomrule
\end{tabular}
\end{table*}

%% file: sections_cr/table_studies.tex
\begin{table*}[t]
\centering
\caption{Characteristics of the 28 studies contributing an effect estimate to the RQ1 and RQ2 syntheses, ordered by effect size. They are 11 controlled trials and 17 uncontrolled deployments, which are analysed separately and never pooled. A negative $g$ means less loneliness with the robot. Duration is in weeks; `--' indicates it was not reported. Effects marked $\dagger$ were recovered from a reported statistic rather than from descriptives (see Section~\ref{sup:derivation}).}
\label{tab:studies}
\small
\setlength{\tabcolsep}{4pt}
\begin{tabular}{llrlllrlrr}
\toprule
Study & Year & $n$ & Design & Robot & Setting & Wk & Measure & $g$ & SE \\
\midrule
Chen et al.~\cite{chen2020social} & 2020 & 20 & single-arm & PARO & care home & 8 & UCLA-20 & $-2.50$ & 0.49 \\
Demira\u{g} \& Hintistan~\cite{demirag2022investigation} & 2022 & 36 & cluster RCT & robotic cat & hospital & 8 & De Jong & $-2.50$$^\dagger$ & 0.44 \\
Chang et al.~\cite{chang2026robot} & 2026 & 80 & quasi-exp & Kebbi Air S & community & 8 & UCLA & $-2.49$$^\dagger$ & 0.26 \\
Chen et al.~\cite{chen2024group} & 2024 & 118 & RCT & PARO & day care centre & 6 & UCLA-20 & $-1.71$ & 0.22 \\
Fogelson et al.~\cite{fogelson2021robotic} & 2022 & 13 & single-arm & Joy for All & care home & 6 & UCLA-10 & $-1.56$ & 0.41 \\
Banks et al.~\cite{banks2008animal} & 2008 & 25 & RCT & AIBO & care home & 8 & UCLA-20 & $-1.54$ & 0.46 \\
Robinson et al.~\cite{robinson2013psychosocial} & 2013 & 34 & RCT & PARO & care home & 12 & UCLA-20 & $-1.08$ & 0.37 \\
Kanamori et al.~\cite{kanamori2002maintenance} & 2002 & 6 & single-arm & AIBO & care home & 7 & AKO & $-1.08$ & 0.43 \\
Lim~\cite{lim2023cognitive} & 2023 & 64 & quasi-exp & PIO & community & 6 & RULS & $-0.94$ & 0.26 \\
Lee~\cite{lee2026effectiveness} & 2026 & 60 & quasi-exp & Hyodol & home & 8 & UCLA-3 & $-0.88$ & 0.42 \\
Chen et al.~\cite{chen2022engagement} & 2024 & 52 & quasi-exp & PARO & care home & 8 & UCLA-20 & $-0.75$ & 0.29 \\
Kang et al.~\cite{kang2024companion} & 2024 & 45 & single-arm & robotic pet & home & 4 & unnamed & $-0.75$ & 0.13 \\
Fields et al.~\cite{fields2019shall} & 2021 & 15 & single-arm & NAO & care home & -- & UCLA-3 & $-0.74$ & 0.29 \\
Laban et al.~\cite{laban2025people} & 2025 & 21 & longitudinal & QTrobot & university (co-located) & -- & ULS-8 & $-0.53$$^\dagger$ & 0.16 \\
Horstmann~\cite{horstmann2023hey} & 2023 & 150 & within-subject & Pepper (video) & lab/online & 0.15 & Hughes-3 & $-0.51$ & 0.05 \\
Papadopoulos et al.~\cite{papadopoulos2021caresses} & 2022 & 22 & RCT & Pepper & care home & 2 & ULS-8 & $-0.47$ & 0.43 \\
Nagata et al.~\cite{nagata2025conversational} & 2025 & 9 & single-arm & RoBoHoN & home & 16 & UCLA-20 & $-0.42$ & 0.28 \\
Hung et al.~\cite{hung2025telepresence} & 2025 & 18 & single-arm & telepresence & care home (mediated) & 8 & De Jong & $-0.38$ & 0.18 \\
Laban et al.~\cite{laban2023building} & 2024 & 39 & longitudinal & Pepper & home (mediated) & 5 & ULS-8 & $-0.35$$^\dagger$ & 0.12 \\
Jung et al.~\cite{jung2025socially} & 2026 & 278 & single-arm & Hyodol & home & 26 & UCLA-20 & $-0.29$ & 0.06 \\
Laban et al.~\cite{laban2025coping} & 2025 & 34 & longitudinal & Pepper & home (mediated) & 5 & ULS-8 & $-0.29$$^\dagger$ & 0.09 \\
Lee et al.~\cite{lee2024exploring} & 2024 & 30 & single-arm & Hyodol & home & 17 & UCLA-20 & $-0.21$$^\dagger$ & 0.14 \\
Kim et al.~\cite{kim2023intervention} & 2023 & 186 & single-arm & companion robot & home & 13 & unnamed & $-0.16$$^\dagger$ & 0.05 \\
Tkatch et al.~\cite{tkatch2020reducing} & 2021 & 168 & single-arm & Joy for All & home & 8.6 & UCLA-10 & $-0.15$$^\dagger$ & 0.08 \\
Murayama \& Takase~\cite{murayama2025evaluating} & 2025 & 68 & RCT & BOCCO emo & home & 4 & UCLA-20 & $-0.14$ & 0.24 \\
Lei et al.~\cite{lei2024socially} & 2024 & 44 & single-arm & Little Baby & home & 1 & UCLA-20 & $-0.08$ & 0.10 \\
Sidner et al.~\cite{sidner2018creating} & 2018 & 18 & 3-arm RCT & Reeti & home & 4.3 & UCLA & $+0.01$$^\dagger$ & 0.47 \\
Kuroishi et al.~\cite{kuroishi2025efficacy} & 2025 & 18 & single-arm & Romi & home & 8 & UCLA-20 & $+0.02$ & 0.19 \\
\bottomrule
\end{tabular}
\end{table*}

%% file: sections_cr/table_notpooled.tex
\begin{table*}[t]
\caption{Eligible but not meta-analysed. The table lists every study that met the eligibility criteria but does not enter a pooled estimate, with the reason. \emph{Availability} means the report does not
give enough to compute an effect; \emph{construct} means the reported association is not about
loneliness as this review defines it; \emph{duplicate} means the sample is already represented.
Only the availability rows bear on availability bias.}
\label{tab:notpooled}
\footnotesize
\begin{tabular}{@{}p{0.17\textwidth}p{0.20\textwidth}p{0.08\textwidth}p{0.47\textwidth}@{}}
\toprule
Track & Study & Reason & Why it is not pooled \\
\midrule
Intervention (RQ1/RQ2) & Wang \& Ma (2025)~\cite{wang2025comparing} & availability & Conference abstract. It reports percentage reductions only (38\% robotic cat, 45\% real cat) and gives no means, SDs, test statistics or $p$ values. \\[2pt]
Intervention (RQ1/RQ2) & Lee et al. (2026)~\cite{lee2026mysterious} & availability & UCLA-LS was measured at three timepoints but is reported only as an unlabelled trajectory figure; no means, SDs or test statistics appear in the text. \\[2pt]
Intervention (RQ1/RQ2) & Wexler et al. (2018)~\cite{wexler2018robotic} & availability & Conference abstract. A single $p<.001$ is shared across four outcomes (delirium, loneliness, falls, companion use), so no loneliness-specific estimate can be isolated. \\[2pt]
Intervention (RQ1/RQ2) & Tan (2026)~\cite{tan2026pilot} & availability & Pilot acceptance study. Loneliness is measured but is not linked to a pre--post or between-group contrast that could be pooled. \\[2pt]
Intervention (RQ1/RQ2) & Bradwell et al. (2022)~\cite{bradwell2022implementing} & availability & Cluster RCT of pet robots. The loneliness tool was administered but returned too few responses; the authors state the impact on loneliness could not be assessed, so no loneliness outcome was reported. \\[2pt]
Intervention (RQ1/RQ2) & Follmann et al. (2021)~\cite{follmann2021reducing} & availability & A test result is reported for the hospital only, and the paper gives no means or SDs, so the between-group effect cannot be computed for all three sites. \\[2pt]
Determinant (RQ3) & Dang \& Liu (2024)~\cite{dang2024viewing} & construct & The reported association is with social connectedness rather than loneliness, which this review treats as a distinct construct. \\[2pt]
Determinant (RQ3) & Li et al. (2020)~\cite{li2020role} & duplicate & The sample is the same as in the companion report by the same first author; the two are merged so the sample is counted once. This is not an availability exclusion. \\[2pt]
Determinant (RQ3) & Jung \& Hahn (2023)~\cite{jung2023social} & availability & No zero-order correlation is reported; loneliness appears only inside a loneliness $\times$ robot-appearance interaction. \\[2pt]
Determinant (RQ3) & Dang \& Liu (2024)~\cite{dang2023social} & construct & The reported association is with social \emph{connectedness}, which this review treats as a distinct construct. \\[2pt]
Determinant (RQ3) & Abubshait et al.\ (2022)~\cite{abubshait2022loneliness} & availability & No zero-order correlation is reported and the design confounds loneliness with cohort, so no usable association can be extracted. \\[2pt]
\bottomrule
\end{tabular}
\end{table*}

%% file: sections_cr/prepost_note.tex
We recovered the correlation for 10 of the 17 uncontrolled studies. The values are
$0.885$ (from a paired $t$)~\cite{horstmann2023hey}; $0.870$~\cite{laban2025coping}, $0.810$~\cite{laban2025people} and $0.740$~\cite{laban2023building} (intraclass correlations reported by
the studies' own mixed models); $0.774$ (from the standard error
of the change)~\cite{lei2024socially}; $0.754$ (from a repeated-measures $F$)~\cite{hung2025telepresence}; $0.723$ (paired $t$)~\cite{lee2024exploring};
$0.542$ (from a reported effect size and its interval)~\cite{jung2025socially}; $0.503$ (repeated-measures $F$)~\cite{fields2019shall}; and
$0.130$ (from a change-score standard deviation; low confidence)~\cite{chen2020social}. The median is $0.75$. The
remaining seven studies~\cite{fogelson2021robotic,kanamori2002maintenance,kang2024companion,kim2023intervention,kuroishi2025efficacy,nagata2025conversational,tkatch2020reducing} report no statistic that identifies the correlation, so we imputed it
from the mean of the studies using the same instrument, since the recovered values track
instrument length as reliability theory predicts. Across the full range of assumed correlations
the pooled estimate moves only between $-0.40$ and $-0.46$. Begg's $p$ stays between $.01$ and
$.02$, while Egger's $p$ moves between $.02$ and $.24$, which is why we report the pooled decline and make no claim about small-study
bias in this family. One estimate comes from a study in which participants watched
pre-recorded clips of a robot, so that no robot was operating during the
interaction~\cite{horstmann2023hey}, and dropping it moves the pooled decline from $-0.43$ to $-0.44$.

%% file: sections_cr/table_restandardised.tex
\begin{table}[t]
\caption{Sensitivity of the RQ1 estimate to the standardiser. Three of the eleven controlled effects are differences in change standardised by the SD of change. Each is re-expressed here on the pooled baseline SD, and the pooled estimate is recomputed with the same model as in the main paper.}
\label{tab:restandardised}
\small
\setlength{\tabcolsep}{4pt}
\begin{tabular}{@{}p{0.50\columnwidth}rrl@{}}
\toprule
Study & \multicolumn{1}{c}{$g$, change SD} & \multicolumn{2}{c}{$g$, baseline SD} \\
\midrule
Banks et al.~\cite{banks2008animal} & $-$1.54 & $-$1.19 & \\
Robinson et al.~\cite{robinson2013psychosocial} & $-$1.08 & $-$0.78 & \\
Chen et al.~\cite{chen2024group} & $-$1.71 & $-$1.96 & \\
\midrule
Pooled estimate & \multicolumn{1}{c}{$k$} & \multicolumn{1}{c}{$g$} & 95\% CI \\
\midrule
All eleven effects, as reported in the main paper & 11 & $-$1.14 & [$-$1.71, $-$0.58] \\
The three change-score effects re-expressed on the baseline SD & 11 & $-$1.11 & [$-$1.69, $-$0.53] \\
Omitting the three change-score effects & 8 & $-$1.03 & [$-$1.83, $-$0.22] \\
Effects standardised by a final-score SD only & 6 & $-$0.91 & [$-$1.73, $-$0.08] \\
\bottomrule
\end{tabular}
\end{table}

%% file: sections_cr/table_derivation.tex
\begin{table*}[t]
\caption{How each pooled effect was derived (1 of 3). \emph{Reported} is the statistic the source paper gives and where it appears; \emph{Route} is how $g$ was obtained from it. Where several assessments are reported, the effect uses the end of the intervention period rather than a later follow-up, and measurements taken after the robot was withdrawn are never pooled. Multi-arm trials are reduced to the robot arm against that study's no-robot comparator, with the remaining arms dropped rather than merged.}
\label{tab:derivation}
\small
\setlength{\tabcolsep}{4pt}
\begin{tabular}{p{0.15\textwidth}p{0.29\textwidth}p{0.24\textwidth}p{0.20\textwidth}}
\toprule
Study & Reported & Route to $g$ & Notes \\
\midrule
\raggedright Kanamori et al.~\cite{kanamori2002maintenance} & \raggedright Table 3: pre to post, $p=.07$; the text gives $p<.05$ & \raggedright Standardised pre--post change, baseline SD & \raggedright Paper in Japanese; $n=6$ \tabularnewline
\raggedright Banks et al.~\cite{banks2008animal} & \raggedright Individual UCLA scores before and after for all 38 participants, supplied by the authors & \raggedright Contrast of change scores & \raggedright Change $-4.42$ (SD 6.32), $n=12$, against $+3.31$ (2.95), $n=13$; the live-dog arm is not pooled \tabularnewline
\raggedright Robinson et al.~\cite{robinson2013psychosocial} & \raggedright Table 1: change $-5.38$ (SD 7.58) against $2.29$ (6.19); $F(1,24)=5.14$, $p=.03$ & \raggedright Contrast of change scores & \raggedright Means adjusted by ANCOVA \tabularnewline
\raggedright Sidner et al.~\cite{sidner2018creating} & \raggedright Change $-0.04$ with the robot against $-0.10$ in the control, no SD of change; ANOVA $p=.9$ & \raggedright Difference in change scores, on the baseline SD & \raggedright Variance from the group sizes \tabularnewline
\raggedright Chen et al.~\cite{chen2020social} & \raggedright Table 2: change from T2 to T4 10.80 (SD 5.70), $d=2.50$ & \raggedright $d$ as reported by the authors & \raggedright Outlying effect; means appear in a figure only \tabularnewline
\raggedright Fields et al.~\cite{fields2019shall} & \raggedright Table 2: pre-test of session 1 to post-test of session 3, $F=2.42$, $p=.08$ & \raggedright Standardised pre--post change, baseline SD & \raggedright  \tabularnewline
\raggedright Tkatch et al.~\cite{tkatch2020reducing} & \raggedright Tables 2 and 3: means 26.49 at T1 and 25.92 at T2; ANOVA $F=3.87$, $p=.02$ & \raggedright Converted from the reported $F$ & \raggedright No SDs reported \tabularnewline
\raggedright Demira\u{g} \& Hintistan~\cite{demirag2022investigation} & \raggedright Table 7: medians and quartiles; Kruskal--Wallis and Mann--Whitney tests all $p<.001$ & \raggedright Post-treatment SMD, means and SDs estimated from medians and quartiles & \raggedright First post-test, at the end of the intervention \tabularnewline
\raggedright Fogelson et al.~\cite{fogelson2021robotic} & \raggedright Table 2: pre to 6 weeks; Friedman test $p<.001$ & \raggedright Standardised pre--post change, baseline SD & \raggedright Reported SDs are small and may be standard errors \tabularnewline
\raggedright Papadopoulos et al.~\cite{papadopoulos2021caresses} & \raggedright Table 4: post-test means and SDs; ANCOVA not significant, $p=.28$ & \raggedright Post-treatment SMD, pooled SD & \raggedright The authors' ANCOVA left out the Japanese participants' ULS-8 data \tabularnewline
\bottomrule
\end{tabular}
\end{table*}
\begin{table*}[t]
\caption{How each pooled effect was derived, continued. The conventions are those of the preceding table.}
\small
\setlength{\tabcolsep}{4pt}
\begin{tabular}{p{0.15\textwidth}p{0.29\textwidth}p{0.24\textwidth}p{0.20\textwidth}}
\toprule
Study & Reported & Route to $g$ & Notes \\
\midrule
\raggedright Horstmann~\cite{horstmann2023hey} & \raggedright $t(149)=6.30$, $p<.001$ & \raggedright Within-subject $d_z$ as reported & \raggedright Young adults; state loneliness \tabularnewline
\raggedright Kim et al.~\cite{kim2023intervention} & \raggedright Abstract: exact $p=.033$, $n=186$ & \raggedright Within-subject $d_z$ from the reported $p$ and $n$ & \raggedright Conference abstract \tabularnewline
\raggedright Lim~\cite{lim2023cognitive} & \raggedright Table 4: post-test means and SDs; change $-11.26$ (SD 9.34) against $-0.55$ (10.64), $t=-4.27$, $p<.001$ & \raggedright Post-treatment SMD, pooled SD & \raggedright Non-equivalent control group \tabularnewline
\raggedright Chen et al.~\cite{chen2024group} & \raggedright Table 4: change from T1 to T2 $-5.36$ (SD 8.35) against $9.18$ (8.58); $t=-9.33$ & \raggedright Contrast of change scores & \raggedright Post-test means appear in a figure only \tabularnewline
\raggedright Chen et al.~\cite{chen2022engagement} & \raggedright Figure 2: between-group $t=-2.75$ at T2 and $t=-5.62$ at T3; interaction $p<.001$ & \raggedright Converted from the between-group $t$ at T2, the end of the intervention & \raggedright Means appear in a figure only \tabularnewline
\raggedright Kang et al.~\cite{kang2024companion} & \raggedright Abstract: 4.31 (SD 1.58) at baseline, 4.62 (1.43) at pre-test and 3.13 (2.04) at post-test, $n=45$ & \raggedright Standardised pre--post change, baseline SD & \raggedright Conference abstract \tabularnewline
\raggedright Laban et al.~\cite{laban2023building} & \raggedright Table 5: session $\beta=-0.05$, $p<.001$ & \raggedright Mixed-model session slope, $\beta\,(\text{sessions}-1)/\mathit{SD}$ & \raggedright  \tabularnewline
\raggedright Lee et al.~\cite{lee2024exploring} & \raggedright Table 2: pre-test 20.80 (SD 12.92), post-test 18.03 (14.40); $t(29)=1.48$, $p=.149$, $d=0.21$ & \raggedright $d$ as reported by the authors & \raggedright Not significant \tabularnewline
\raggedright Lei et al.~\cite{lei2024socially} & \raggedright Table 3: Day 1 to Day 7, difference 0.037 (SE 0.043), $p=.38$ & \raggedright Standardised pre--post change, baseline SD & \raggedright Not significant; Day 7 is the end of the trial \tabularnewline
\raggedright Hung et al.~\cite{hung2025telepresence} & \raggedright Table 4: T0 to T2, $F(2)=4.08$, $p=.026$ & \raggedright Standardised pre--post change, baseline SD & \raggedright  \tabularnewline
\bottomrule
\end{tabular}
\end{table*}
\begin{table*}[t]
\caption{How each pooled effect was derived, continued. The conventions are those of the preceding table.}
\small
\setlength{\tabcolsep}{4pt}
\begin{tabular}{p{0.15\textwidth}p{0.29\textwidth}p{0.24\textwidth}p{0.20\textwidth}}
\toprule
Study & Reported & Route to $g$ & Notes \\
\midrule
\raggedright Kuroishi et al.~\cite{kuroishi2025efficacy} & \raggedright Results: $45.2\pm8.0$ at registration and $45.4\pm10.3$ at 2 months, $n=18$ & \raggedright Standardised pre--post change, baseline SD & \raggedright No reduction \tabularnewline
\raggedright Laban et al.~\cite{laban2025coping} & \raggedright Table 6: session $\beta=-0.05$, $p<.001$ & \raggedright Mixed-model session slope, $\beta\,(\text{sessions}-1)/\mathit{SD}$ & \raggedright  \tabularnewline
\raggedright Laban et al.~\cite{laban2025people} & \raggedright Table I: session $\beta=-0.15$, $p<.001$ & \raggedright Mixed-model session slope, $\beta\,(\text{sessions}-1)/\mathit{SD}$ & \raggedright  \tabularnewline
\raggedright Murayama \& Takase~\cite{murayama2025evaluating} & \raggedright Table 2: post-test means and SDs; change $-3.7$ against $-0.6$, difference in differences $-3.1$ [$-5.9$, $-0.4$], $p=.03$ & \raggedright Post-treatment SMD, pooled SD & \raggedright Replies spoken by the robot were written by human operators \tabularnewline
\raggedright Nagata et al.~\cite{nagata2025conversational} & \raggedright Median 37 (IQR 6) before and 35 (8) after; $r=.40$, $d=.42$, $p=.23$ & \raggedright $d$ as reported by the authors & \raggedright Small sample \tabularnewline
\raggedright Chang et al.~\cite{chang2026robot} & \raggedright Table 3: GEE group$\times$time $\beta=-12.48$, SE 0.81, $p<.001$. Table 2: means and SDs before and after & \raggedright Mixed-model group$\times$time term, on the baseline SD & \raggedright Baseline imbalance, 26.85 against 21.80 \tabularnewline
\raggedright Jung et al.~\cite{jung2025socially} & \raggedright Section 3.3: $g=0.29$ [0.17, 0.40], $p<.001$ & \raggedright $g$ as reported by the authors & \raggedright  \tabularnewline
\raggedright Lee~\cite{lee2026effectiveness} & \raggedright Table 2: pre-test 4.7 (SD 1.7) against 3.4 (1.1), post-test 3.7 (1.1) against 3.4 (0.8). Table 3: group$\times$time $\beta=-0.85$, SE 0.40, $p=.04$ & \raggedright Mixed-model group$\times$time term, on the pooled post-test SD & \raggedright Robot group lonelier at baseline \tabularnewline
\bottomrule
\end{tabular}
\end{table*}

%% file: sections_cr/table_rob.tex
\begin{table*}[t]
\caption{Cochrane RoB~2~\cite{sterne2019rob2} domain judgments for the randomised trials. The domains are D1 randomisation process, D2 deviations from intended interventions, D3 missing outcome data, D4 measurement of the outcome and D5 selection of the reported result. The last three trials are eligible but were not meta-analysed (Section~\ref{sup:notpooled}), and two of them are reported only as conference abstracts.}
\label{tab:rob}
\small
\setlength{\tabcolsep}{4pt}
\begin{tabular}{p{0.24\textwidth}cccccl}
\toprule
Study & D1 & D2 & D3 & D4 & D5 & Overall \\
\midrule
\raggedright Robinson et al. (2013)~\cite{robinson2013psychosocial} & SC & SC & L & SC & SC & Some concerns \\
\raggedright Papadopoulos et al. (2022)~\cite{papadopoulos2021caresses} & SC & SC & SC & SC & H & High \\
\raggedright Murayama \& Takase (2025)~\cite{murayama2025evaluating} & SC & L & L & SC & L & Some concerns \\
\raggedright Chen et al. (2024)~\cite{chen2024group} & SC & L & L & SC & SC & Some concerns \\
\raggedright Banks et al. (2008)~\cite{banks2008animal} & SC & SC & SC & SC & SC & Some concerns \\
\raggedright Demira\u{g} \& Hintistan (2022)~\cite{demirag2022investigation} & H & SC & L & SC & SC & High \\
\raggedright Sidner et al. (2018)~\cite{sidner2018creating} & SC & SC & SC & SC & SC & Some concerns \\
\raggedright Wexler et al. (2018)~\cite{wexler2018robotic} & SC & SC & SC & SC & SC & Some concerns \\
\raggedright Wang \& Ma (2025)~\cite{wang2025comparing} & SC & SC & SC & SC & SC & Some concerns \\
\raggedright Bradwell et al. (2022)~\cite{bradwell2022implementing} & L & SC & H & SC & SC & High \\
\bottomrule
\end{tabular}
\end{table*}

\begin{table*}[t]
\caption{ROBINS-I~\cite{sterne2016robins} domain judgments for the non-randomised studies, controlled and single-arm. The domains are D1 confounding, D2 selection of participants, D3 classification of interventions, D4 deviations from intended interventions, D5 missing data, D6 measurement of outcomes and D7 selection of the reported result. Evidence appraised with ROBINS-I starts at High rather than at Low, because the tool assesses confounding against a hypothetical target trial.}
\small
\setlength{\tabcolsep}{4pt}
\begin{tabular}{p{0.24\textwidth}p{0.28\textwidth}cccccccl}
\toprule
Study & Design & D1 & D2 & D3 & D4 & D5 & D6 & D7 & Overall \\
\midrule
\raggedright Lim (2023)~\cite{lim2023cognitive} & \raggedright Non-equivalent control group, pre-test and post-test & S & M & L & M & M & S & M & Serious \\
\raggedright Chang et al. (2026)~\cite{chang2026robot} & \raggedright Pre-post with comparison group; two centres allocated by lottery & S & M & L & M & L & S & M & Serious \\
\raggedright Follmann et al. (2021)~\cite{follmann2021reducing} & \raggedright Uncontrolled implementation study comparing types of contact & C & S & M & S & M & S & C & Critical \\
\raggedright Chen et al. (2024)~\cite{chen2022engagement} & \raggedright Quasi-experimental, repeated measures; floors allocated by coin toss & M & M & L & M & M & S & S & Serious \\
\raggedright Lee (2026)~\cite{lee2026effectiveness} & \raggedright Pretest-posttest control group design & S & M & L & M & NI & M & M & Serious \\
\raggedright Kanamori et al. (2002)~\cite{kanamori2002maintenance} & \raggedright Case report, single-arm pre-post & C & S & M & S & NI & C & S & Critical \\
\raggedright Hung et al. (2025)~\cite{hung2025telepresence} & \raggedright Single-arm pre-post, mixed methods & S & S & M & M & L & S & S & Serious \\
\raggedright Lei et al. (2024)~\cite{lei2024socially} & \raggedright Single-group pre-post, mixed methods & S & M & S & M & S & M & L & Serious \\
\raggedright Fogelson et al. (2022)~\cite{fogelson2021robotic} & \raggedright Single-arm pre-post with follow-up, mixed methods & S & M & L & M & S & S & M & Serious \\
\raggedright Kang et al. (2024)~\cite{kang2024companion} & \raggedright Single-arm interrupted time series; conference abstract & S & S & NI & NI & NI & S & S & Serious \\
\raggedright Fields et al. (2021)~\cite{fields2019shall} & \raggedright Single-arm exploratory pilot, three sessions & S & M & L & M & M & S & S & Serious \\
\raggedright Jung et al. (2026)~\cite{jung2025socially} & \raggedright Single-arm retrospective pre-post, multi-site & S & S & S & M & M & M & M & Serious \\
\raggedright Horstmann (2023)~\cite{horstmann2023hey} & \raggedright Single-arm, single-session pre-post, online & S & M & L & L & L & S & L & Serious \\
\raggedright Nagata et al. (2025)~\cite{nagata2025conversational} & \raggedright Single-arm feasibility study, pre-post & S & M & L & M & S & S & M & Serious \\
\raggedright Chen et al. (2020)~\cite{chen2020social} & \raggedright Single-group before-and-after with an observation phase & S & M & L & M & L & S & M & Serious \\
\raggedright Laban et al. (2024)~\cite{laban2023building} & \raggedright Longitudinal repeated measures; single-arm for loneliness & S & M & L & L & L & S & L & Serious \\
\raggedright Laban et al. (2025)~\cite{laban2025coping} & \raggedright Longitudinal repeated measures, single-arm & S & M & L & L & L & S & L & Serious \\
\raggedright Laban et al. (2025)~\cite{laban2025people} & \raggedright Secondary analysis of a single-arm intervention & S & M & L & M & NI & S & M & Serious \\
\raggedright Tkatch et al. (2021)~\cite{tkatch2020reducing} & \raggedright Single-arm pre-post, three surveys & S & S & M & M & S & S & S & Serious \\
\raggedright Lee et al. (2026)~\cite{lee2026mysterious} & \raggedright Qualitative longitudinal study with a quantitative strand & S & C & M & S & C & S & C & Critical \\
\raggedright Kim et al. (2023)~\cite{kim2023intervention} & \raggedright Single-group pre-post, three months; conference abstract & S & S & NI & NI & NI & S & S & Serious \\
\raggedright Lee et al. (2024)~\cite{lee2024exploring} & \raggedright One-group pre-post, mixed methods & S & M & L & M & S & S & M & Serious \\
\raggedright Kuroishi et al. (2025)~\cite{kuroishi2025efficacy} & \raggedright Single-arm pre-post within a municipal project & S & M & L & M & NI & M & M & Serious \\
\bottomrule
\end{tabular}
\end{table*}

\begin{table*}[t]
\caption{MMAT~2018~\cite{hong2018mmat} criterion judgments for the studies contributing to RQ3. The criteria are those of the MMAT category each study falls into, shown in the second column. The last four rows are intervention studies. Three of them also report results for RQ3, which is what we appraised here, and the last one has no poolable effect.}
\small
\setlength{\tabcolsep}{4pt}
\begin{tabular}{p{0.24\textwidth}p{0.28\textwidth}cccccl}
\toprule
Study & MMAT category & C1 & C2 & C3 & C4 & C5 & Criteria met \\
\midrule
\raggedright Eyssel \& Reich (2013)~\cite{eyssel2013loneliness} & \raggedright Quantitative randomised controlled & ? & ? & Y & N & Y & 2 \\
\raggedright Eyssel \& Pfundmair (2015)~\cite{eyssel2015predictors} & \raggedright Quantitative randomised controlled & ? & ? & Y & N & Y & 2 \\
\raggedright Li et al. (2020)~\cite{li2020trait} & \raggedright Quantitative descriptive & N & N & Y & ? & Y & 2 \\
\raggedright Li et al. (2020)~\cite{li2020role} & \raggedright Quantitative descriptive & N & N & Y & ? & ? & 1 \\
\raggedright Li et al. (2020)~\cite{li2020state} & \raggedright Quantitative randomised controlled & ? & Y & ? & N & Y & 2 \\
\raggedright Dang \& Liu (2023)~\cite{dang2023lonely} & \raggedright Quantitative descriptive & Y & N & Y & Y & Y & 4 \\
\raggedright Feng \& Dang (2025)~\cite{feng2024avoid} & \raggedright Quantitative descriptive & Y & N & Y & Y & Y & 4 \\
\raggedright Leichtmann et al. (2025)~\cite{leichtmann2025lonely} & \raggedright Quantitative descriptive & Y & ? & Y & ? & Y & 3 \\
\raggedright Dang \& Liu (2024)~\cite{dang2023social} & \raggedright Quantitative randomised controlled & ? & ? & Y & N & Y & 2 \\
\raggedright Dang \& Liu (2024)~\cite{dang2024viewing} & \raggedright Quantitative randomised controlled & ? & ? & Y & N & Y & 2 \\
\raggedright Jung \& Hahn (2023)~\cite{jung2023social} & \raggedright Quantitative descriptive & N & N & Y & ? & ? & 1 \\
\raggedright Abubshait et al. (2022)~\cite{abubshait2022loneliness} & \raggedright Quantitative non-randomised & N & ? & Y & N & ? & 1 \\
\raggedright Laban et al. (2023)~\cite{laban2023opening} & \raggedright Quantitative descriptive & Y & N & Y & ? & Y & 3 \\
\raggedright Penner \& Eyssel (2022)~\cite{penner2022germ} & \raggedright Quantitative randomised controlled & ? & ? & Y & N & Y & 2 \\
\raggedright Dang \& Bertrandias (2025)~\cite{dang2025beyond} & \raggedright Quantitative descriptive & ? & N & Y & Y & ? & 2 \\
\raggedright Heck et al. (2025)~\cite{heck2025embodied} & \raggedright Quantitative descriptive & N & N & Y & ? & ? & 1 \\
\raggedright Chiu et al. (2022)~\cite{chiu2022association} & \raggedright Quantitative descriptive & ? & N & Y & ? & ? & 1 \\
\raggedright K\"uhne et al. (2022)~\cite{kuhne2022social} & \raggedright Quantitative descriptive & N & N & Y & ? & Y & 2 \\
\raggedright Huppertz et al. (2023)~\cite{huppertz2023associations} & \raggedright Quantitative descriptive & Y & N & Y & N & Y & 3 \\
\raggedright Horstmann (2023)~\cite{horstmann2023hey} & \raggedright Quantitative descriptive & N & N & Y & ? & ? & 1 \\
\raggedright Chen et al. (2024)~\cite{chen2022engagement} & \raggedright Quantitative non-randomised & ? & Y & Y & N & Y & 3 \\
\raggedright Laban et al. (2025)~\cite{laban2025people} & \raggedright Quantitative descriptive & Y & N & Y & ? & Y & 3 \\
\raggedright Tan (2026)~\cite{tan2026pilot} & \raggedright Quantitative non-randomised & N & Y & ? & N & Y & 2 \\
\bottomrule
\end{tabular}
\end{table*}

\noindent
The ratings are abbreviated as L low, SC some concerns, M moderate, S serious, C critical, H high and NI no information. For MMAT, Y means yes, N means no and ? means cannot tell. Self-report was not treated as a defect in any of these appraisals. Loneliness is defined as a subjective state and the standard instruments measure it by asking, so no external criterion exists against which an answer could be checked, and a downgrade on that basis would apply to every study alike. A self-report can be distorted by demand, so we recorded instead whether each study reported telling participants that loneliness was the target of the intervention.

%% file: sections_cr/included_studies.tex
\label{app:included}

Every included study is listed here and cited, so the included
set can be checked against the reference list in full.

\subsection*{RQ1 and RQ2: efficacy and exposure ($n=34$)}

\begin{itemize}\setlength{\itemsep}{1pt}
  \item Kanamori et al. (2002)~\cite{kanamori2002maintenance}
  \item Banks et al. (2008)~\cite{banks2008animal}
  \item Robinson et al. (2013)~\cite{robinson2013psychosocial}
  \item Sidner et al. (2018)~\cite{sidner2018creating}
  \item Wexler et al. (2018)~\cite{wexler2018robotic}
  \item Chen et al. (2020)~\cite{chen2020social}
  \item Fields et al. (2021)~\cite{fields2019shall}
  \item Follmann et al. (2021)~\cite{follmann2021reducing}
  \item Tkatch et al. (2021)~\cite{tkatch2020reducing}
  \item Bradwell et al. (2022)~\cite{bradwell2022implementing}
  \item Demira\u{g} \& Hintistan (2022)~\cite{demirag2022investigation}
  \item Fogelson et al. (2022)~\cite{fogelson2021robotic}
  \item Papadopoulos et al. (2022)~\cite{papadopoulos2021caresses}
  \item Horstmann (2023)~\cite{horstmann2023hey}
  \item Kim et al. (2023)~\cite{kim2023intervention}
  \item Lim (2023)~\cite{lim2023cognitive}
  \item Chen et al. (2024)~\cite{chen2022engagement}
  \item Chen et al. (2024)~\cite{chen2024group}
  \item Kang et al. (2024)~\cite{kang2024companion}
  \item Laban et al. (2024)~\cite{laban2023building}
  \item Lee et al. (2024)~\cite{lee2024exploring}
  \item Lei et al. (2024)~\cite{lei2024socially}
  \item Hung et al. (2025)~\cite{hung2025telepresence}
  \item Kuroishi et al. (2025)~\cite{kuroishi2025efficacy}
  \item Laban et al. (2025)~\cite{laban2025coping}
  \item Laban et al. (2025)~\cite{laban2025people}
  \item Murayama \& Takase (2025)~\cite{murayama2025evaluating}
  \item Nagata et al. (2025)~\cite{nagata2025conversational}
  \item Wang \& Ma (2025)~\cite{wang2025comparing}
  \item Chang et al. (2026)~\cite{chang2026robot}
  \item Jung et al. (2026)~\cite{jung2025socially}
  \item Lee (2026)~\cite{lee2026effectiveness}
  \item Lee et al. (2026)~\cite{lee2026mysterious}
  \item Tan (2026)~\cite{tan2026pilot}
\end{itemize}

\subsection*{RQ3: loneliness as a determinant of interaction ($n=19$)}

\begin{itemize}\setlength{\itemsep}{1pt}
  \item Eyssel \& Reich (2013)~\cite{eyssel2013loneliness}
  \item Eyssel \& Pfundmair (2015)~\cite{eyssel2015predictors}
  \item Li et al. (2020)~\cite{li2020role}
  \item Li et al. (2020)~\cite{li2020state}
  \item Li et al. (2020)~\cite{li2020trait}
  \item Abubshait et al.\ (2022)~\cite{abubshait2022loneliness}
  \item Chiu et al. (2022)~\cite{chiu2022association}
  \item K\"uhne et al. (2022)~\cite{kuhne2022social}
  \item Penner \& Eyssel (2022)~\cite{penner2022germ}
  \item Dang \& Liu (2023)~\cite{dang2023lonely}
  \item Huppertz et al. (2023)~\cite{huppertz2023associations}
  \item Jung \& Hahn (2023)~\cite{jung2023social}
  \item Laban et al. (2023)~\cite{laban2023opening}
  \item Dang \& Liu (2024)~\cite{dang2023social}
  \item Dang \& Liu (2024)~\cite{dang2024viewing}
  \item Dang \& Bertrandias (2025)~\cite{dang2025beyond}
  \item Feng \& Dang (2025)~\cite{feng2024avoid}
  \item Heck et al. (2025)~\cite{heck2025embodied}
  \item Leichtmann et al. (2025)~\cite{leichtmann2025lonely}
\end{itemize}

\subsection*{Sought but not retrieved ($n=1$)}

\begin{itemize}\setlength{\itemsep}{1pt}
  \item Kosinski et al. (2025)~\cite{kosinski2025exploring}
\end{itemize}

%% file: sections_cr/table_describe.tex
\begin{table*}[p]
\centering
\rotatebox{90}{\begin{minipage}{0.97\textheight}
\caption{The 15 studies of RQ1, which compared a robot with a control group. $N$ gives the people analysed in the robot group and in the comparison group, or everyone who took part when the study could not be pooled. \emph{Group} says who the study recruited, and \emph{community} means volunteers with no clinical indication beyond age. Five of the 15 studies recruited such volunteers. \emph{Control} is what moved and spoke for the robot, which was its own software, a hidden operator (Wizard of Oz, WoZ) or a remote user. A negative $g$ means less loneliness with the robot. Section~\ref{sup:notpooled} gives the reason for each study that was not pooled. A dash means that the paper does not report it. A country in square brackets is not stated in the paper, and we took it from where the authors work or recruited.}
\label{tab:describe}
\scriptsize
\setlength{\tabcolsep}{0.00325\linewidth}
\renewcommand{\arraystretch}{1.12}
\begin{tabular}{@{}p{0.0787\linewidth}p{0.0704\linewidth}p{0.0414\linewidth}p{0.0621\linewidth}p{0.0911\linewidth}p{0.0456\linewidth}p{0.0746\linewidth}p{0.0663\linewidth}p{0.0456\linewidth}p{0.0787\linewidth}p{0.0663\linewidth}p{0.0829\linewidth}p{0.0663\linewidth}p{0.0456\linewidth}@{}}
\toprule
\raggedright Study & \raggedright Design & \raggedright $N$ & \raggedright Group & \raggedright Participants & \raggedright Mean age; women & \raggedright Setting and country & \raggedright Robot & \raggedright Control & \raggedright Sessions & \raggedright Length & \raggedright Comparison & \raggedright Loneliness scale & \raggedright $g$ \tabularnewline
\midrule
\raggedright Banks et al. (2008)~\cite{banks2008animal} & \raggedright RCT & \raggedright 12 / 13 & \raggedright care home & \raggedright care-home residents scoring as lonely, without dementia & \raggedright -- & \raggedright care homes, USA & \raggedright AIBO (pet-like) & \raggedright not stated & \raggedright 8 weekly visits of 30~min & \raggedright 8 weeks & \raggedright no visits; a third group met a living dog & \raggedright UCLA, 20 items & \raggedright $-1.54$ \tabularnewline
\raggedright Bradwell et al. (2022)~\cite{bradwell2022implementing} & \raggedright cluster RCT, 8 homes & \raggedright 83 in all & \raggedright care home, including dementia & \raggedright care-home residents, with moderate dementia on average & \raggedright 87.2; 73\% & \raggedright care homes, UK & \raggedright Joy for All (pet-like) & \raggedright not stated & \raggedright free use & \raggedright 4 months & \raggedright usual care & \raggedright Campaign to End Loneliness, 3 items & \raggedright not pooled \tabularnewline
\raggedright Chang et al. (2026)~\cite{chang2026robot} & \raggedright quasi-experiment, 2 centres & \raggedright 40 / 40 & \raggedright community & \raggedright people aged 65 or older, without dementia & \raggedright --; 61\% & \raggedright community centres, Taiwan & \raggedright Kebbi Air S (humanoid) & \raggedright software & \raggedright weekly, in groups of about 5; 16~h in all & \raggedright 8 weeks & \raggedright usual activities & \raggedright UCLA & \raggedright $-2.49$ \tabularnewline
\raggedright Chen et al. (2024)~\cite{chen2022engagement} & \raggedright quasi-experiment, by floor & \raggedright 26 / 26 & \raggedright dementia and depression & \raggedright people with dementia and depression & \raggedright 80.4; 54\% & \raggedright care homes, Taiwan & \raggedright PARO (pet-like) & \raggedright software & \raggedright 24 of 60~min, 3 a week & \raggedright 8 weeks, and again 1 month later & \raggedright usual activities & \raggedright UCLA, 20 items & \raggedright $-0.75$ \tabularnewline
\raggedright Chen et al. (2024)~\cite{chen2024group} & \raggedright RCT & \raggedright 58 / 60 & \raggedright dementia & \raggedright people with mild dementia & \raggedright 81.1; 67\% & \raggedright day care centres, Taiwan & \raggedright PARO (pet-like) & \raggedright software & \raggedright 6 weekly, of 30~min, in groups of 6 & \raggedright 6 weeks, and again 1 month later & \raggedright usual group activities & \raggedright UCLA, 20 items & \raggedright $-1.71$ \tabularnewline
\raggedright Demira\u{g} \& Hintistan (2022)~\cite{demirag2022investigation} & \raggedright cluster RCT & \raggedright 18 / 18 & \raggedright haemodialysis & \raggedright patients on haemodialysis & \raggedright 65.6; 50\% & \raggedright hospital, Turkey & \raggedright robotic cat (pet-like) & \raggedright software & \raggedright 8 weekly, of 20~min & \raggedright 8 weeks, and again 1 and 2 months later & \raggedright usual treatment; a third group kept a fish & \raggedright De Jong Gierveld, 11 items & \raggedright $-2.50$ \tabularnewline
\raggedright Follmann et al. (2021)~\cite{follmann2021reducing} & \raggedright observational, with comparison & \raggedright 70 in all & \raggedright hospital patients & \raggedright nursing-home residents and patients of a geriatric hospital & \raggedright 83; 73\% & \raggedright 2 nursing homes and a hospital, by video, Germany & \raggedright temi (humanoid) & \raggedright software & \raggedright 1 to 15 video visits & \raggedright 2 months & \raggedright no contact, or contact by phone, window or tablet & \raggedright Hughes, 3 items & \raggedright not pooled \tabularnewline
\raggedright Lee (2026)~\cite{lee2026effectiveness} & \raggedright quasi-experiment & \raggedright 30 / 30 & \raggedright community & \raggedright people aged 65 or older who live alone & \raggedright 79.9; 83\% & \raggedright home, South Korea & \raggedright Hyodol (tabletop or other) & \raggedright software & \raggedright free use & \raggedright 2 months & \raggedright usual services & \raggedright UCLA, 3 items & \raggedright $-0.88$ \tabularnewline
\raggedright Lim (2023)~\cite{lim2023cognitive} & \raggedright quasi-experiment & \raggedright 31 / 33 & \raggedright community & \raggedright people aged 65 or older who live alone & \raggedright --; 89\% & \raggedright senior centres, South Korea & \raggedright PIO (pet-like) & \raggedright software & \raggedright 12 of 50~min, 2 a week, in groups of up to 10 & \raggedright 6 weeks & \raggedright no programme & \raggedright UCLA, 20 items & \raggedright $-0.94$ \tabularnewline
\raggedright Murayama \& Takase (2025)~\cite{murayama2025evaluating} & \raggedright RCT & \raggedright 34 / 34 & \raggedright community & \raggedright lonely people aged 65 or older who live alone & \raggedright 82.3; 94\% & \raggedright home, Japan & \raggedright BOCCO emo (humanoid) & \raggedright WoZ & \raggedright free use & \raggedright 4 weeks & \raggedright no robot & \raggedright UCLA, 20 items & \raggedright $-0.14$ \tabularnewline
\raggedright Papadopoulos et al. (2022)~\cite{papadopoulos2021caresses} & \raggedright RCT & \raggedright 12 / 10 & \raggedright care home & \raggedright care-home residents & \raggedright 81.9; 67\% & \raggedright care homes, England and Japan & \raggedright Pepper (humanoid) & \raggedright software & \raggedright 6 of 3~h & \raggedright 2 weeks & \raggedright usual care; a third group had a less adapted robot & \raggedright UCLA, 8 items & \raggedright $-0.47$ \tabularnewline
\raggedright Robinson et al. (2013)~\cite{robinson2013psychosocial} & \raggedright RCT & \raggedright 17 / 17 & \raggedright care home & \raggedright residents of a care home & \raggedright --; 68\% & \raggedright care home, New Zealand & \raggedright PARO (pet-like) & \raggedright software & \raggedright 24 of 60~min, 2 a week, in groups & \raggedright 12 weeks & \raggedright usual activities, such as crafts and bus trips & \raggedright UCLA, 20 items & \raggedright $-1.08$ \tabularnewline
\raggedright Sidner et al. (2018)~\cite{sidner2018creating} & \raggedright RCT & \raggedright 8 / 10 & \raggedright community & \raggedright people aged 55 or older who live alone & \raggedright 66 & \raggedright home, [USA] & \raggedright Reeti (tabletop or other) & \raggedright software & \raggedright free use, at least once a day & \raggedright 30 days & \raggedright no robot; a third group had an on-screen agent & \raggedright UCLA & \raggedright $+0.01$ \tabularnewline
\raggedright Wang \& Ma (2025)~\cite{wang2025comparing} & \raggedright RCT & \raggedright 180 in all & \raggedright chronic loneliness & \raggedright older people with chronic loneliness & \raggedright -- & \raggedright -- & \raggedright robotic cat (pet-like) & \raggedright not stated & \raggedright -- & \raggedright 6 months & \raggedright usual care; a third group met a real cat & \raggedright UCLA & \raggedright not pooled \tabularnewline
\raggedright Wexler et al. (2018)~\cite{wexler2018robotic} & \raggedright RCT & \raggedright 80 / 80 & \raggedright hospital patients & \raggedright hospital patients over 65 & \raggedright -- & \raggedright hospital & \raggedright robotic cat or dog (pet-like) & \raggedright not stated & \raggedright free use & \raggedright the hospital stay & \raggedright daily 15~min visit from a nursing student & \raggedright UCLA, 3 items & \raggedright not pooled \tabularnewline
\bottomrule
\end{tabular}
\end{minipage}}
\end{table*}

\begin{table*}[p]
\centering
\rotatebox{90}{\begin{minipage}{0.97\textheight}
\caption{The 19 studies of RQ2, which followed people who used a robot without a control group. $N$ is the number of people analysed. Nine of the 19 studies recruited community volunteers. The other columns are as in Table~\ref{tab:describe}. A dash means that the paper does not report it. A country in square brackets is not stated in the paper, and we took it from where the authors work or recruited.}
\label{tab:describe2}
\scriptsize
\setlength{\tabcolsep}{0.00325\linewidth}
\renewcommand{\arraystretch}{1.12}
\begin{tabular}{@{}p{0.0830\linewidth}p{0.0874\linewidth}p{0.0350\linewidth}p{0.0699\linewidth}p{0.1136\linewidth}p{0.0481\linewidth}p{0.0830\linewidth}p{0.0743\linewidth}p{0.0481\linewidth}p{0.0918\linewidth}p{0.0699\linewidth}p{0.0699\linewidth}p{0.0481\linewidth}@{}}
\toprule
\raggedright Study & \raggedright Design & \raggedright $N$ & \raggedright Group & \raggedright Participants & \raggedright Mean age; women & \raggedright Setting and country & \raggedright Robot & \raggedright Control & \raggedright Sessions & \raggedright Length & \raggedright Loneliness scale & \raggedright $g$ \tabularnewline
\midrule
\raggedright Chen et al. (2020)~\cite{chen2020social} & \raggedright one group, repeated measures, after 8 weeks without the robot & \raggedright 20 & \raggedright depression & \raggedright people with depression & \raggedright 81.1; 65\% & \raggedright care home, Taiwan & \raggedright PARO (pet-like) & \raggedright software & \raggedright free use & \raggedright 8 weeks & \raggedright UCLA, 20 items & \raggedright $-2.50$ \tabularnewline
\raggedright Fields et al. (2021)~\cite{fields2019shall} & \raggedright one group, repeated measures & \raggedright 15 & \raggedright care home, including dementia & \raggedright care-home residents, 7 of them with dementia & \raggedright 85.8; 73\% & \raggedright care homes, USA & \raggedright NAO (humanoid) & \raggedright software & \raggedright 3 of 10~min & \raggedright -- & \raggedright UCLA, 3 items & \raggedright $-0.74$ \tabularnewline
\raggedright Fogelson et al. (2022)~\cite{fogelson2021robotic} & \raggedright one group, repeated measures & \raggedright 13 & \raggedright dementia & \raggedright people with dementia & \raggedright 89.6; 89\% & \raggedright care home, USA & \raggedright Joy for All (pet-like) & \raggedright software & \raggedright free use & \raggedright 6 weeks & \raggedright UCLA, 10 items & \raggedright $-1.56$ \tabularnewline
\raggedright Horstmann (2023)~\cite{horstmann2023hey} & \raggedright one group, before and after & \raggedright 150 & \raggedright community & \raggedright people aged 18 to 35, mostly students & \raggedright 22.5; 65\% & \raggedright laboratory and online, by video, [Germany] & \raggedright Pepper (humanoid) & \raggedright software & \raggedright 1 & \raggedright one session & \raggedright Hughes, 3 items & \raggedright $-0.51$ \tabularnewline
\raggedright Hung et al. (2025)~\cite{hung2025telepresence} & \raggedright one group, repeated measures & \raggedright 18 & \raggedright care home, including dementia & \raggedright care-home residents, some of them with dementia & \raggedright --; 44\% & \raggedright care homes, by video, Canada & \raggedright telepresence robot (telepresence) & \raggedright remote user & \raggedright free use, for video calls with family & \raggedright 8 weeks & \raggedright De Jong Gierveld, 6 items & \raggedright $-0.38$ \tabularnewline
\raggedright Jung et al. (2026)~\cite{jung2025socially} & \raggedright one group, before and after & \raggedright 278 & \raggedright community & \raggedright people aged 65 or older in rural areas & \raggedright 80.7; 89\% & \raggedright home, [South Korea] & \raggedright Hyodol (tabletop or other) & \raggedright software & \raggedright free use & \raggedright about 6 months & \raggedright UCLA, 20 items & \raggedright $-0.29$ \tabularnewline
\raggedright Kanamori et al. (2002)~\cite{kanamori2002maintenance} & \raggedright one group, before and after & \raggedright 6 & \raggedright care home & \raggedright 5 care-home residents and 1 person living at home & \raggedright 70.8; 83\% & \raggedright care home, Japan & \raggedright AIBO (pet-like) & \raggedright software & \raggedright 20 of 60~min, about 4 a week & \raggedright 7 weeks & \raggedright AKO & \raggedright $-1.08$ \tabularnewline
\raggedright Kang et al. (2024)~\cite{kang2024companion} & \raggedright one group, repeated measures, with 2 before the robot & \raggedright 45 & \raggedright depression & \raggedright women aged 65 or older with symptoms of depression & \raggedright --; 100\% & \raggedright home & \raggedright robotic cat or dog (pet-like) & \raggedright not stated & \raggedright free use & \raggedright 1 month & \raggedright not named & \raggedright $-0.75$ \tabularnewline
\raggedright Kim et al. (2023)~\cite{kim2023intervention} & \raggedright one group, before and after & \raggedright 186 & \raggedright depression & \raggedright older people receiving welfare services for depression or isolation & \raggedright -- & \raggedright home, [South Korea] & \raggedright companion robot (not described) & \raggedright software & \raggedright free use & \raggedright 3 months & \raggedright not named & \raggedright $-0.16$ \tabularnewline
\raggedright Kuroishi et al. (2025)~\cite{kuroishi2025efficacy} & \raggedright one group, before and after & \raggedright 18 & \raggedright community & \raggedright city residents aged over 40 & \raggedright 75.8 & \raggedright home, Japan & \raggedright Romi (tabletop or other) & \raggedright software & \raggedright free use & \raggedright 2 months & \raggedright UCLA, 20 items & \raggedright $+0.02$ \tabularnewline
\raggedright Laban et al. (2024)~\cite{laban2023building} & \raggedright randomised to two topics, all with the robot & \raggedright 39 & \raggedright community & \raggedright adults & \raggedright 36.4; 54\% & \raggedright home, by video, UK & \raggedright Pepper (humanoid) & \raggedright WoZ & \raggedright 10 of 5 to 10~min, 2 a week & \raggedright 5 weeks & \raggedright UCLA, 8 items & \raggedright $-0.35$ \tabularnewline
\raggedright Laban et al. (2025)~\cite{laban2025coping} & \raggedright one group, repeated measures & \raggedright 34 & \raggedright informal caregivers & \raggedright informal caregivers & \raggedright 39.2; 68\% & \raggedright home, by video, UK & \raggedright Pepper (humanoid) & \raggedright WoZ & \raggedright 10 of 5 to 10~min, 2 a week & \raggedright 5 weeks & \raggedright UCLA, 8 items & \raggedright $-0.29$ \tabularnewline
\raggedright Laban et al. (2025)~\cite{laban2025people} & \raggedright one group, repeated measures & \raggedright 21 & \raggedright community & \raggedright university students & \raggedright -- & \raggedright university campus, [UK] & \raggedright QTrobot (humanoid) & \raggedright software & \raggedright 5 & \raggedright -- & \raggedright UCLA, 8 items & \raggedright $-0.53$ \tabularnewline
\raggedright Lee et al. (2024)~\cite{lee2024exploring} & \raggedright one group, before and after & \raggedright 30 & \raggedright community & \raggedright Korean American immigrants aged 65 or older & \raggedright 82.6; 73\% & \raggedright home, USA & \raggedright Hyodol (tabletop or other) & \raggedright software & \raggedright free use & \raggedright 4 months & \raggedright UCLA, 20 items & \raggedright $-0.21$ \tabularnewline
\raggedright Lee et al. (2026)~\cite{lee2026mysterious} & \raggedright one group, repeated measures & \raggedright 12 & \raggedright severe disabilities & \raggedright 4 older adults, 4 middle-aged men with low income and 4 people with severe disabilities & \raggedright 67.3; 33\% & \raggedright home, South Korea & \raggedright Hyodol (tabletop or other) & \raggedright software & \raggedright free use & \raggedright 8 months & \raggedright UCLA, 20 items & \raggedright not pooled \tabularnewline
\raggedright Lei et al. (2024)~\cite{lei2024socially} & \raggedright one group, repeated measures & \raggedright 44 & \raggedright community & \raggedright people aged 60 or older who live alone & \raggedright 77.2; 82\% & \raggedright home, in part by video, China & \raggedright Little Baby (tabletop or other) & \raggedright remote user & \raggedright a daily video chat of at least 15~min, and free use & \raggedright 1 week, and again 1 week later & \raggedright UCLA, 20 items & \raggedright $-0.08$ \tabularnewline
\raggedright Nagata et al. (2025)~\cite{nagata2025conversational} & \raggedright one group, before and after & \raggedright 9 & \raggedright cognitive impairment & \raggedright people with cognitive impairment who live alone & \raggedright 81.9; 78\% & \raggedright home, Japan & \raggedright RoBoHoN (humanoid) & \raggedright software & \raggedright free use & \raggedright 16 weeks & \raggedright UCLA, 20 items & \raggedright $-0.42$ \tabularnewline
\raggedright Tan (2026)~\cite{tan2026pilot} & \raggedright one group, repeated measures & \raggedright 15 & \raggedright community & \raggedright women aged 60 to 75 who live alone & \raggedright --; 100\% & \raggedright community centre, Singapore & \raggedright LOVOT (pet-like) & \raggedright software & \raggedright 3 of 15~min & \raggedright 4 weeks & \raggedright UCLA, 20 items & \raggedright not pooled \tabularnewline
\raggedright Tkatch et al. (2021)~\cite{tkatch2020reducing} & \raggedright one group, repeated measures & \raggedright 168 & \raggedright community & \raggedright lonely people aged 65 or older & \raggedright --; 55\% & \raggedright home, USA & \raggedright robotic cat or dog (pet-like) & \raggedright not stated & \raggedright free use & \raggedright 60 days & \raggedright UCLA, 10 items & \raggedright $-0.15$ \tabularnewline
\bottomrule
\end{tabular}
\end{minipage}}
\end{table*}

\begin{table*}[p]
\centering
\rotatebox{90}{\begin{minipage}{0.97\textheight}
\caption{The 22 studies with results for RQ3, on how loneliness relates to the way people see or use a robot. The last three rows are studies from Tables~\ref{tab:describe} and~\ref{tab:describe2} that also report such results. The other 19 address RQ3 only, and all 19 recruited community volunteers. With the five in Table~\ref{tab:describe} and the nine in Table~\ref{tab:describe2}, that makes 33 of the 53 studies. The other 20 studies, ten in each of those two tables, recruited the groups named there. The last column says whether the study enters the model in Section~4.5 of the paper, and \emph{acceptance} means that it enters only the separate analysis of acceptance (Section~\ref{sup:acceptance}). A range gives the lowest and the highest value across the studies in one paper. \emph{Induced in the experiment} means that the experiment made people feel lonely or excluded, or asked them to read about a lonely person. A dash means that the paper does not report it. A country in square brackets is not stated in the paper, and we took it from where the authors work or recruited.}
\label{tab:describe3}
\scriptsize
\setlength{\tabcolsep}{0.00325\linewidth}
\renewcommand{\arraystretch}{1.12}
\begin{tabular}{@{}p{0.0842\linewidth}p{0.0842\linewidth}p{0.0709\linewidth}p{0.1064\linewidth}p{0.0620\linewidth}p{0.0709\linewidth}p{0.0886\linewidth}p{0.0886\linewidth}p{0.1064\linewidth}p{0.1108\linewidth}p{0.0620\linewidth}@{}}
\toprule
\raggedright Study & \raggedright Design & \raggedright $N$ & \raggedright Participants & \raggedright Mean age; women & \raggedright Country & \raggedright Robot & \raggedright How the robot was shown & \raggedright Loneliness & \raggedright Outcome & \raggedright In the model \tabularnewline
\midrule
\raggedright Abubshait et al.\ (2022)~\cite{abubshait2022loneliness} & \raggedright comparison of two samples & \raggedright 128, with loneliness measured in 64 & \raggedright students, and online participants & \raggedright 20.5--35; 52--67\% & \raggedright [USA] & \raggedright six faces from robot to human & \raggedright pictures & \raggedright UCLA, 20 items & \raggedright mind, likeability, trust & \raggedright no \tabularnewline
\raggedright Chiu et al. (2022)~\cite{chiu2022association} & \raggedright survey & \raggedright 173 & \raggedright Chinese immigrants aged 45 or older & \raggedright 62.2; 77\% & \raggedright New Zealand & \raggedright companion robots in general & \raggedright short video & \raggedright De Jong Gierveld, 6 items & \raggedright acceptance & \raggedright acceptance \tabularnewline
\raggedright Dang \& Bertrandias (2025)~\cite{dang2025beyond} & \raggedright two surveys and two experiments & \raggedright 996 & \raggedright online participants, some aged 65 or older & \raggedright 39--52.7; 48--51\% & \raggedright UK and USA & \raggedright REMPA & \raggedright written description & \raggedright emotional and social loneliness, 5 items each; induced in the experiment in two studies & \raggedright attachment, social integration & \raggedright yes \tabularnewline
\raggedright Dang \& Liu (2023)~\cite{dang2023lonely} & \raggedright three surveys and one experiment & \raggedright 1,590 & \raggedright online participants & \raggedright 29.2--36.9; 59--63\% & \raggedright USA and China & \raggedright Lovot and Jibo & \raggedright description and pictures & \raggedright UCLA, 20 items & \raggedright mind, preference for a humanlike robot & \raggedright yes \tabularnewline
\raggedright Dang \& Liu (2024)~\cite{dang2023social} & \raggedright three experiments & \raggedright 599 & \raggedright online participants & \raggedright 29.1--31.0; 35--37\% & \raggedright China & \raggedright several, including Lovot & \raggedright video and pictures & \raggedright induced in the experiment & \raggedright mind & \raggedright no \tabularnewline
\raggedright Dang \& Liu (2024)~\cite{dang2024viewing} & \raggedright three experiments & \raggedright 1,000 & \raggedright online participants & \raggedright 28.4--30.1; 63--67\% & \raggedright China & \raggedright Jibo and Lovot & \raggedright pictures & \raggedright induced in the experiment & \raggedright mind & \raggedright no \tabularnewline
\raggedright Eyssel \& Pfundmair (2015)~\cite{eyssel2015predictors} & \raggedright experiment & \raggedright 68 & \raggedright people recruited on a university campus & \raggedright 23.7; 49\% & \raggedright Germany & \raggedright Pleo & \raggedright working robot in the room & \raggedright induced in the experiment & \raggedright humanlikeness, mind, likeability & \raggedright yes \tabularnewline
\raggedright Eyssel \& Reich (2013)~\cite{eyssel2013loneliness} & \raggedright experiment & \raggedright 34 & \raggedright students & \raggedright 29.1 & \raggedright Germany & \raggedright FloBi & \raggedright picture & \raggedright induced in the experiment & \raggedright mind, human essence & \raggedright yes \tabularnewline
\raggedright Feng \& Dang (2025)~\cite{feng2024avoid} & \raggedright five surveys & \raggedright 1,575 & \raggedright online participants & \raggedright 30.1--44.1; 52--65\% & \raggedright China and UK & \raggedright Eilik, Pepper & \raggedright picture and description & \raggedright UCLA, 10 items & \raggedright mind & \raggedright yes \tabularnewline
\raggedright Heck et al. (2025)~\cite{heck2025embodied} & \raggedright survey & \raggedright 250 & \raggedright students & \raggedright 25.7; 45\% & \raggedright UK & \raggedright robots in general & \raggedright not shown & \raggedright De Jong Gierveld, emotional and social & \raggedright attitudes to robots and AI & \raggedright yes \tabularnewline
\raggedright Huppertz et al. (2023)~\cite{huppertz2023associations} & \raggedright survey & \raggedright 61 & \raggedright residents of two living facilities for older people & \raggedright 77.5; 66\% & \raggedright Germany & \raggedright a socially assistive robot & \raggedright photograph & \raggedright UCLA, 20 items & \raggedright acceptance & \raggedright acceptance \tabularnewline
\raggedright Jung \& Hahn (2023)~\cite{jung2023social} & \raggedright experiment & \raggedright 137 & \raggedright students & \raggedright 22.8; 61\% & \raggedright [South Korea] & \raggedright Robomaster S1, NAO, AIBO & \raggedright video & \raggedright UCLA, 20 items & \raggedright mind, likeability, intention to buy & \raggedright no \tabularnewline
\raggedright K\"uhne et al. (2022)~\cite{kuhne2022social} & \raggedright survey & \raggedright 135 & \raggedright mostly students and graduates & \raggedright 26.1; 79\% & \raggedright Germany and nearby & \raggedright robots in general & \raggedright not shown & \raggedright UCLA, 20 items & \raggedright wish for a robot companion, acceptance & \raggedright yes \tabularnewline
\raggedright Laban et al. (2023)~\cite{laban2023opening} & \raggedright 10 sessions over 5 weeks & \raggedright 39 & \raggedright adults & \raggedright 36.4; 54\% & \raggedright [UK] & \raggedright Pepper & \raggedright live video & \raggedright UCLA, 8 items & \raggedright self-disclosure & \raggedright yes \tabularnewline
\raggedright Leichtmann et al. (2025)~\cite{leichtmann2025lonely} & \raggedright one survey and two field studies & \raggedright 558 & \raggedright online participants, passers-by and museum visitors & \raggedright 30.0--40.5; 47--60\% & \raggedright Austria and Germany & \raggedright industrial arm & \raggedright video; working robot behind glass & \raggedright UCLA, 6 and 3 items & \raggedright competence, social need, touching & \raggedright yes \tabularnewline
\raggedright Li et al. (2020)~\cite{li2020role} & \raggedright three studies with videos & \raggedright 539, with loneliness analysed in 423 & \raggedright students and online participants & \raggedright 29.0--31.2; 46--51\% & \raggedright [China] & \raggedright prototype & \raggedright video & \raggedright UCLA, 20 items & \raggedright warmth, competence, human traits & \raggedright no \tabularnewline
\raggedright Li et al. (2020)~\cite{li2020state} & \raggedright experiment & \raggedright 224 & \raggedright online participants & \raggedright 29.3; 63\% & \raggedright [China] & \raggedright prototype & \raggedright picture & \raggedright induced in the experiment & \raggedright warmth, human traits & \raggedright yes \tabularnewline
\raggedright Li et al. (2020)~\cite{li2020trait} & \raggedright three surveys & \raggedright 470 & \raggedright students and online participants & \raggedright 19.8--29.7; 37--57\% & \raggedright [China] & \raggedright prototype & \raggedright picture; working robot in the room & \raggedright UCLA, 20 items & \raggedright warmth, human traits, acceptance & \raggedright yes \tabularnewline
\raggedright Penner \& Eyssel (2022)~\cite{penner2022germ} & \raggedright experiment & \raggedright 138 & \raggedright adults, mostly students and employees & \raggedright 29.4; 67\% & \raggedright [Germany] & \raggedright NAO & \raggedright picture and description & \raggedright induced in the experiment, and measured with 3 items & \raggedright self-disclosure, warmth & \raggedright yes \tabularnewline
\raggedright Chen et al. (2024)~\cite{chen2022engagement} & \raggedright quasi-experiment, robot group only & \raggedright 26 & \raggedright people with dementia and depression & \raggedright 81.8; 65\% & \raggedright Taiwan & \raggedright PARO & \raggedright working robot in the room & \raggedright UCLA, 20 items & \raggedright engagement rated by an observer & \raggedright no \tabularnewline
\raggedright Horstmann (2023)~\cite{horstmann2023hey} & \raggedright one group & \raggedright 150 & \raggedright people aged 18 to 35, mostly students & \raggedright 22.5; 65\% & \raggedright [Germany] & \raggedright Pepper & \raggedright video clips & \raggedright UCLA, 12 items; De Jong Gierveld, 6 items & \raggedright sociability, liking & \raggedright yes \tabularnewline
\raggedright Laban et al. (2025)~\cite{laban2025people} & \raggedright 5 sessions & \raggedright 21 & \raggedright university students & \raggedright -- & \raggedright [UK] & \raggedright QTrobot & \raggedright working robot in the room & \raggedright UCLA, 8 items & \raggedright topics of self-disclosure & \raggedright no \tabularnewline
\bottomrule
\end{tabular}
\end{minipage}}
\end{table*}

%% file: sections_cr/table_acceptance.tex
\begin{table*}[t]
\caption{Loneliness and acceptance of a robot. A negative $r$ means that lonelier people accept the robot less. The pooled value comes from the three-level model~\cite{noortgate2012three} that we used for the other RQ3 outcomes. For Chiu et al.\ we computed $r$ from the numbers of people who accepted a robot among those who said that they felt lonely (59 of 87) and those who did not (58 of 86).}
\label{tab:acceptance}
\footnotesize
\begin{tabular}{@{}p{0.11\textwidth}p{0.035\textwidth}p{0.215\textwidth}p{0.15\textwidth}p{0.235\textwidth}r@{}}
\toprule
Study & $N$ & Participants & How the robot was shown & What was measured & $r$ \\
\midrule
Chiu et al.~\cite{chiu2022association} & 173 & Chinese immigrants aged 45 or older & short video & would accept a robot as a companion & $+0.00$ \\
Huppertz et al.~\cite{huppertz2023associations} & 61 & residents of two living facilities for older people & photograph & acceptance scale (STAM-14, nine items) & $+0.06$ \\
Horstmann~\cite{horstmann2023hey} & 150 & people aged 18 to 35, mostly students & recorded video clips & social attraction & $-0.19$ \\
K\"uhne et al.~\cite{kuhne2022social} & 135 & mostly students and graduates & not shown & would like a robot at home & $+0.14$ \\
 &  &  &  & would like a robot at a counter & $+0.05$ \\
 &  &  &  & would like a robot at a school & $+0.13$ \\
 &  &  &  & would like a robot in a hospital & $+0.07$ \\
 &  &  &  & would like a robot in other public places & $+0.14$ \\
Li et al.~\cite{li2020trait} & 212 & people recruited at a university & working robot in the room & liking the robot & $-0.29$ \\
 &  &  &  & willingness to use the robot & $-0.16$ \\
\midrule
Pooled ($k=5$) & & & & 10 correlations & $-0.06$ [$-0.20$, $+0.09$] \\
\bottomrule
\end{tabular}
\end{table*}